\pdfoutput=1
\documentclass[11pt,a4paper]{article}
\usepackage[margin=2.4cm]{geometry}
\usepackage[T1]{fontenc}
\usepackage[utf8]{inputenc}
\DeclareUnicodeCharacter{00D7}{\ensuremath{\times}}
\usepackage{mathptmx}
\usepackage{graphicx}
\usepackage{amsmath}
\usepackage{amssymb}
\usepackage{array}
\usepackage{booktabs}
\usepackage{longtable}
\usepackage[numbers,sort&compress]{natbib}
\usepackage{enumitem}
\usepackage[table]{xcolor}
\usepackage{authblk}

\usepackage{xfp}
  \usepackage{fmtcount}
  \newcommand{\pct}[1]{\fpeval{round(100*(#1),0)}\,\%}
  \newcommand{\pctd}[1]{\fpeval{round(100*(#1),1)}\,\%}
  \newcommand{\nw}[1]{\numberstringnum{#1}}
  \newcommand{\Rsq}{$R^2$}
  \graphicspath{{figures/}}

\usepackage[colorlinks=true,linkcolor=blue!60!black,citecolor=blue!60!black]{hyperref}

\setlist[itemize]{leftmargin=1.4em,itemsep=1pt,topsep=2pt}
\newcolumntype{L}[1]{>{\raggedright\arraybackslash}p{#1}}
\newcommand{\cmark}{\textcolor{green!50!black}{\checkmark}}
\newcommand{\xmark}{\textcolor{gray}{--}}

\newcommand{\NBench}{32}
\newcommand{\NRetro}{24}
\newcommand{\NMild}{4}
\newcommand{\NSat}{3}
\newcommand{\LibForms}{34}
\newcommand{\LibFamilies}{32}
\newcommand{\ClassByFit}{17}
\newcommand{\MedianRsq}{0.996}
\newcommand{\NWinFamilies}{13}
\newcommand{\TopFamilyWins}{6}
\newcommand{\IWCells}{77}
\newcommand{\IWDatasets}{29}
\newcommand{\IWBeatsMedian}{72}
\newcommand{\IWNRanked}{32}
\newcommand{\RegCells}{74}
\newcommand{\RegDatasets}{28}
\newcommand{\RegPostPeakCells}{17}
\newcommand{\RegPreLadderCells}{43}
\newcommand{\RegPreLadderDist}{5.31}
\newcommand{\RegAtPeakCells}{20}
\newcommand{\RegPostPeakDist}{2.66}
\newcommand{\RegPDatasets}{21}
\newcommand{\RegPCells}{80}
\newcommand{\JitRobust}{21}
\newcommand{\JitLevelPct}{1.5}
\newcommand{\JitRuns}{100}
\newcommand{\BootConfident}{18}
\newcommand{\LooAgree}{20}
\newcommand{\LogspaceTotal}{31}
\newcommand{\AiccConvFlips}{2}
\newcommand{\AiccConvTotal}{32}
\newcommand{\SemDomainP}{0.40}
\newcommand{\SemShapeP}{0.62}
\newcommand{\NRetroDerived}{1}
\newcommand{\IWRawFail}{3}
\newcommand{\ShapeN}{22}
\newcommand{\RepPreFitted}{0.483}
\newcommand{\RepPreObs}{0.315}
\newcommand{\DigiRMS}{1.24}
\newcommand{\DigiPerTrace}{0.88}
\newcommand{\DigiMarkerLo}{0.04}
\newcommand{\DigiMarkerHi}{1.42}
\newcommand{\WinPairedN}{17}
\newcommand{\WinTailA}{15\%}
\newcommand{\WinTailB}{50\%}
\newcommand{\CSUnique}{22}
\newcommand{\CSUniqueFour}{16}
\newcommand{\CSMaxRivals}{3}
\newcommand{\GammaPeakWins}{2}
\newcommand{\CovGapTight}{0.02}
\newcommand{\CovGapLoose}{0.05}
\newcommand{\CovDPNear}{22}
\newcommand{\CovDPCSFour}{7}
\newcommand{\CovDPWins}{2}
\newcommand{\CovGHNear}{22}
\newcommand{\CovGHCSFour}{3}
\newcommand{\CovHamNear}{13}
\newcommand{\CovHamCSFour}{4}
\newcommand{\CovUSLNear}{6}
\newcommand{\CovUSLCSFour}{1}
\newcommand{\CovGLONear}{21}
\newcommand{\CovGLOCSFour}{5}
\newcommand{\CovHSNear}{25}
\newcommand{\CovHSCSFour}{9}
\newcommand{\CovWSNear}{27}
\newcommand{\CovWSCSFour}{8}
\newcommand{\CovWSWins}{5}
\newcommand{\CovBPWins}{4}
\newcommand{\CovFDPNear}{26}
\newcommand{\CovFDPCSFour}{8}
\newcommand{\CovPairNear}{27}
\newcommand{\CovBothN}{17}
\newcommand{\RobWinBeforeObs}{0.009}
\newcommand{\RobWinBeforeN}{17}
\newcommand{\RobWinBeforeBCN}{8}
\newcommand{\RobPBeforeObs}{0.070}
\newcommand{\RobPBeforeN}{43}
\newcommand{\RobPBeforeBCN}{19}
\newcommand{\RobWinBeforeCILo}{0.009}
\newcommand{\RobWinBeforeCIHi}{0.603}
\newcommand{\RobLargeLossPct}{10}
\newcommand{\RobWinBeforeLargeLossN}{9}
\newcommand{\RobWinBeforeCapOneFit}{0.010}
\newcommand{\RobWinBeforeCapOneBC}{0.011}
\newcommand{\RobWinBeforeCapOneHalfFit}{0.023}
\newcommand{\RobWinBeforeCapOneHalfBC}{0.088}
\newcommand{\RobWinBeforeCapTwoFit}{0.035}
\newcommand{\RobWinBeforeCapTwoBC}{0.356}
\newcommand{\RobWinBeforeCapTwoCurvesObsBetter}{14}
\newcommand{\RobWinBeforeCapTwoCurvesN}{17}
\newcommand{\RobWinBeforeCapTwoSignP}{0.013}
\newcommand{\RobWinBeforeCapThreeFit}{0.149}
\newcommand{\RobWinBeforeCapThreeBC}{0.563}
\newcommand{\RobWinBeforeCapFourFit}{0.323}
\newcommand{\RobWinBeforeCapFourBC}{0.598}
\newcommand{\RobWinBeforeCapFullFit}{0.482}
\newcommand{\RobWinBeforeCapFullBC}{0.695}
\newcommand{\RobPBeforeCapOneFit}{0.074}
\newcommand{\RobPBeforeCapOneBC}{0.148}
\newcommand{\RobPBeforeCapOneHalfFit}{0.026}
\newcommand{\RobPBeforeCapOneHalfBC}{0.054}
\newcommand{\RobPBeforeCapTwoFit}{0.019}
\newcommand{\RobPBeforeCapTwoBC}{0.071}
\newcommand{\RobPBeforeCapTwoCurvesFitBetter}{11}
\newcommand{\RobPBeforeCapTwoCurvesN}{17}
\newcommand{\RobPBeforeCapTwoSignP}{0.332}
\newcommand{\RobPBeforeCapThreeFit}{0.082}
\newcommand{\RobPBeforeCapThreeBC}{0.479}
\newcommand{\RobPBeforeCapFourFit}{0.091}
\newcommand{\RobPBeforeCapFourBC}{0.603}
\newcommand{\RobPBeforeCapFullFit}{0.092}
\newcommand{\RobPBeforeCapFullBC}{0.603}
\newcommand{\PkcNeverPeakN}{12}
\newcommand{\PkcWinRisingNeverPeak}{5}
\newcommand{\PkcWinRising}{4}
\newcommand{\PkcWinCapFullFit}{0.027}
\newcommand{\PkcWinCapFullBetter}{4}
\newcommand{\PkcWinCapFullSignP}{0.125}
\newcommand{\LocCorpusDigitized}{29}
\newcommand{\LocFormsSR}{2}
\newcommand{\LocFormsDerived}{4}
\newcommand{\LocFormsLit}{26}
\newcommand{\LocFormsEq}{2}
\newcommand{\LocFormsMaxK}{5}
\newcommand{\LocNestedPairs}{23}
\newcommand{\LocSRCorpus}{5}
\newcommand{\LocSRSim}{2}
\newcommand{\LocSRSeeds}{3}
\newcommand{\LocSRIter}{400}
\newcommand{\LocSRSize}{20}
\newcommand{\LocSRMaxK}{5}
\newcommand{\LocSRCurve}{4}
\newcommand{\LocRetroThreshold}{0.25}
\newcommand{\LocMildThreshold}{0.05}
\newcommand{\LocRestarts}{50}
\newcommand{\LocRestartsWindow}{20}
\newcommand{\LocDETrigger}{0.9}
\newcommand{\LocPolishTol}{0.01}
\newcommand{\LocArchiveDigits}{17}
\newcommand{\LocMinTrain}{7}
\newcommand{\LocMinTest}{2}
\newcommand{\LocCutsPct}{60, 70 and 80}
\newcommand{\LocPeakFactors}{0.5, 0.67, 0.83, 1 and 1.25}
\newcommand{\LocCapFactors}{1, 1.5, 2, 3 and 4}
\newcommand{\LocGrid}{2000}
\newcommand{\LocStablePct}{80}
\newcommand{\LocBootReps}{200}
\newcommand{\LocBootTop}{5}
\newcommand{\LocBoot}{10{,}000}
\newcommand{\LocIWPastN}{72}
\newcommand{\LocSmallLossN}{8}
\newcommand{\LocSmallLossMax}{0.035}
\newcommand{\LocLargeLossMin}{0.482}
\newcommand{\LocAutoReps}{30}
\newcommand{\LocAutoSizes}{100}
\newcommand{\LocAutoNmax}{500}
\newcommand{\LocAutoRsqLo}{0.982}
\newcommand{\LocAutoRsqHi}{0.993}
\newcommand{\LocAutoChiLo}{2.9\times10^{2}}
\newcommand{\LocNaschFullNmax}{1000}
\newcommand{\SuscOptLo}{0.71}
\newcommand{\SuscOptHi}{1.00}
\newcommand{\SuscRatioThree}{810}
\newcommand{\SuscBenchWindows}{80}
\newcommand{\SuscEqN}{44}
\newcommand{\SuscEqBeforeN}{27}
\newcommand{\SuscEqBeforeSplit}{11}
\newcommand{\SuscEqLaterN}{17}
\newcommand{\SuscEqLaterSplit}{2}
\newcommand{\SuscEqBehindMed}{16}
\newcommand{\SuscHalfMedRatio}{1.6}
\newcommand{\SuscLaterMedRatio}{1.01}
\definecolor{clsA}{HTML}{e34948}\definecolor{clsB}{HTML}{eda100}
\definecolor{clsC}{HTML}{4a3aa7}\definecolor{clsD}{HTML}{2a78d6}
\definecolor{clsE}{HTML}{1baf7a}\definecolor{clsF}{HTML}{eb6834}

\begin{document}

\title{\Large Common Scalability Laws Across Ten Fields \\and the Limits of Locating the Optimum}

 \author[1,2]{Heiko Hamann\thanks{Corresponding author: \href{mailto:heiko.hamann@uni-konstanz.de}{heiko.hamann@uni-konstanz.de}}}
\affil[1]{Department of Computer and Information Science, University of Konstanz, Konstanz, Germany}
\affil[2]{Centre for the Advanced Study of Collective Behaviour, Konstanz, Germany}
\date{January 3, 2027}
\maketitle

\begin{abstract}

As roads fill with cars, electrolytes become more concentrated, or animal groups grow larger, performance can rise to a peak and then decline.
Different disciplines describe this behavior with their own scalability laws, including the Universal Scalability Law (USL), swarm interference models, Kohlrausch's conductivity law, and the Lamb–Oseen vortex profile.
We ask what these laws have in common and whether a fitted law can locate an optimum beyond the measured sizes.
We fit \LibForms{} functional forms to \NBench{} performance curves from ten fields, \NRetro{} of them with a clear decline past the optimum.
On \CovPairNear{} curves, at least one of two forms, the double power law and the generalized interference law, achieves a near-best fit (\Rsq{} within \CovGapTight{} of the best fit on that curve).
We derived both laws by adding up the outputs of parallel tasks, showing how their sensitivity to interference shapes overall performance.
Concerning the challenge of locating the optimum, even a law that fits the full curve closely can misjudge the optimal system size when fitted only to measurements below the peak.
We prove that, within our interference model, even a curve with a finite optimum can be approximated arbitrarily closely over any finite range by one that grows without bound.
When we fitted data up to one measurement before the optimum and allowed recommendations across the full measured range, the selected fit lost more than
\RobLargeLossPct\,\% of peak performance on \RobWinBeforeLargeLossN{} of \RobWinBeforeN{} curves.
The same mathematical forms fit scalability curves across remarkably different fields. By showing where extrapolation breaks down, our benchmark gives researchers a common way to test which measurements of interference, coordination, and resource use can help predict where performance peaks.
The recurrence of the same curve shapes across disciplines opens a path toward a predictive science of scalability. The goal is to understand how interactions among individual units determine when whole systems grow, saturate, or decline, and to predict which interventions can extend their productive range.

\end{abstract}

\section{Introduction}\label{sec:intro}

Scalability laws describe how natural phenomena and engineered systems change as their scales increase or decrease, enabling predictions beyond observed scales.
The square--cube law, for example, states that surface area grows with the square of a characteristic length, whereas volume grows with its cube~\cite{schmidtnielsen1984scaling}.
Power laws of the form $Y\propto N^\alpha$ relate specific observables over particular scaling regimes, including metabolic rate to body mass~\cite{kleiber1932body}, urban infrastructure to population~\cite{bettencourt2007growth}, and neural-network loss to model size, dataset size, or training compute~\cite{kaplan2020scaling}.
However, a single power law cannot represent performance that rises, reaches a finite optimum, and then declines. This behavior, termed retrograde scalability, arises when the benefits of increasing load, concentration, workload, or interaction intensity are eventually overtaken by congestion, interference, inhibition, or coordination costs.

Rise--optimum--decline responses occur in biological transport~\cite{jensen2013optimal}, photosynthesis under excessive irradiance~\cite{platt1980photoinhibition}, cellular growth under macromolecular crowding~\cite{pang2023optimal}, resource harvesting~\cite{schaefer1954aspects}, animal collectives~\cite{krause2002living}, electrical conductivity in concentrated electrolytes~\cite{haase1965equilibrium,casteel1972specific}, road-traffic flow~\cite{nagel1992cellular}, crowd evacuation~\cite{helbing2000simulating}, parallel computing~\cite{gunther2008general}, random-access communication~\cite{abramson1970aloha}, and robotic multi-agent systems~\cite{hamann2021scalability,Kuckling2024}, and performance degradation also occurs in multi-agent language-model systems~\cite{kim2026capable}.
That the same pattern appears in so many fields motivates a shared description.

These systems do not necessarily share a literal measure of size, but they do share a common loading experiment.
A~single scalar effective-load variable increases relative to a fixed or capacity-limited background, and the system response can be measured using a scalar performance metric.
Depending on the domain, effective load is expressed as a unit count or density, a material concentration or a forcing rate, or the range, degree, or strength of interactions.
Increasing effective load can expand productive capacity, transport, exploration, or cooperation while simultaneously intensifying crowding, impedance, interference, resource contention, or coordination overhead.

Across complex systems, measurements over a limited range of scales are used to infer how collective performance~$P$ depends on system size~$N$.
A~central question is whether a fitted relationship can predict the location of a performance optimum beyond the measured range.
In biological systems, such an optimum is a feature of the observed relationship to explain or predict, while it does not need to represent a design choice or an evolutionary target~\cite{sibly83,krause2002living}.
In engineered systems, the same inference can inform the choice of an operating size.
Practitioners measure performance over a limited range, fit a scalability law and read the best size off the fitted curve.
In computing, capacity planning with the Universal Scalability Law (USL) follows this procedure~\cite{gunther2007guerrilla}.
A~few load tests give the coefficients, and the fitted curve, if it has a peak, gives the load of maximum throughput.
In swarm robotics, models of performance over group size serve to predict the best group size~\cite{lerman2002mathematical,hamann2013towards}.
Each additional measurement costs robots, machines, or time.  Extrapolation is therefore most useful when the peak lies beyond the measured range.
The difficulty is that several forms can fit the observations equally well while predicting different optima. Some may predict no peak at all.
This practice assumes that a law exists, that model selection can find it from finite data, and that it remains valid beyond the data.
A~system may follow no simple law, and several functional forms, that is, formulas~$P(N)$ for performance as a function of size~$N$, may fit the data equally well.

Scalability laws have mostly been proposed and fitted, within one field, from Amdahl's law and the USL in computing to interference models of robot swarms~\cite{hamann2013towards}.
Amdahl's law~\cite{amdahl1967validity} and Gustafson's law~\cite{gustafson1988reevaluating} describe a speedup that levels off for a fixed workload or keeps growing for a scaled one.
The USL adds a term for coherency delay that makes throughput decline~\cite{gunther2008general}.
For robot swarms, an interference term gives a peak at an intermediate group size~\cite{lerman2002mathematical,hamann2013towards}.
In fisheries, a curve of the same kind can relate stock and recruitment~\cite{shepherd1982versatile}.
Hamann and Reina~\cite{hamann2021scalability} showed that one mechanistic model can be fitted to six curves from three fields, although without competing forms.

Related questions have been studied within single fields.
For thermal performance curves, which also rise, peak, and decline, a comparison of 83 forms on 2,739 datasets found no form that is generally preferable~\cite{kontopoulos2024universal}.
Castro et al.~\cite{castro2020turning} found that the turning point of an epidemic cannot be calculated with certainty before it is reached.
Functional forms have also been compared by their extrapolation in neural scaling~\cite{alabdulmohsin2022revisiting,caballero2023broken}, and named distributional laws have been tested against alternatives across disciplines~\cite{clauset2009power}.
Hence, it is known that a close fit can recommend a wrong optimum and that a peak is hard to predict from data before it.
It is not known whether the scalability laws of different fields have a common basis, nor how much performance is lost when a fitted law sets the system size.
We therefore ask how few forms suffice to describe scalability curves from many fields and how much performance is lost when a form selected from partial data guides the choice of size.

This paper makes three contributions.
First, we fit competing laws to retrograde performance curves from ten fields and find that a few broad forms describe nearly all of them.
Second, we show that several of these laws, proposed separately in different fields, follow from one model of tasks that lose output to interference.
The model also explains why laws that agree at the measured sizes can disagree beyond them.
Third, we measure how much performance is lost at the size that a fitted law recommends, depending on whether the measurements stop before or after the optimum.
To our knowledge, no earlier study has done this for performance curves from many fields.

\subsection{Fitting retrograde performance scalability}
\label{sec:intro:retrograde}
In this paper, we target retrograde performance scalability: cases in which adding nominally productive units eventually reduces a performance measure oriented so that larger values are better.
We sought curves measured over a wide enough range to reveal a decline and retained saturating curves as controls.
Of the 32 benchmark curves, 24 show a clear decline past the observed optimum, four decline mildly, and three level off.
On the remaining curve, a decline appears only after transforming the original performance measure (Sec.~\ref{sec:methods:corpus}).
In practice, one selects a candidate functional form and fits it to measured performance data~\cite{gunther2008general,hayes2002how}, and then uses the fitted curve to estimate characteristic scales, optima, asymptotes, or scaling exponents~\cite{jensen2013optimal,hamann20}.

By assembling performance-versus-scale curves from many otherwise heterogeneous systems and analyzing them through a common model-selection framework, we ask whether their retrograde regimes reveal transferable scalability classes and large-scale behavior, or merely local descriptions of particular observation windows and scaling protocols.
Using a fitted law to choose a group size~\cite{hayes2002how,hamann20} assumes that a suitable law exists, that finite observations can identify it, and that it holds beyond the measured range.
We test the resulting choice of size by comparing its measured performance with the best performance on the full curve.

\subsection{Approach}
\label{sec:intro:approach}
Table~\ref{tab:master} lists the \NBench{} benchmark curves (see Sec.~\ref{sec:corpus}).
They span ten fields: swarm robotics (foraging, coverage, transport, taxis, and collective decision-making), multi-agent pathfinding in warehouse logistics, collective animal behavior (fish schools and group-hunting predators), road traffic, database systems, scientific computing, computer networks, electrochemistry, statistical physics, and active matter.
Most curves were digitized from published figures.

Against these datasets we fit a library of \LibForms{} parametric functions (see Sec.~\ref{sec:functionLibrary}), collected from the disciplines that produced them: Amdahl's law and the Universal Scalability Law from parallel computing~\cite{amdahl1967validity,gunther2007guerrilla}, interference models from swarm robotics~\cite{hamann2013towards,hayes2002how}, Michaelis--Menten and Hill kinetics from biochemistry~\cite{michaelis1913kinetik,hill1910possible}, the logistic, Gompertz, Richards, and Weibull growth and cumulative-distribution forms~\cite{verhulst1838notice,gompertz1825nature,richards1959flexible,weibull1951statistical}, the Gumbel distribution~\cite{gumbel1958statistics} and lognormal and gamma peak shapes from statistics, the Kohlrausch conductivity law and a Planck-type form from physical chemistry and physics~\cite{kohlrausch1900quadratwurzel,onsager1927theorie,planck1901gesetz}, the Lamb--Oseen vortex profile from fluid dynamics~\cite{hamel1917spiral,oseen1912wirbel}, two forms suggested by our own symbolic-regression search~\cite{cranmer2023pysr}, four forms that we derive from models of tasks that lose output to interference, and two forms inspired by a search with EqFind~\cite{eqfind2026} giving us a broken power law and we adapted a double power law with an additive constant (see Sec.~\ref{sec:functionLibrary}).

We also include linear, power-law, and quadratic baselines.
Two pairs of functions differ only in parameterization. Amdahl's law is equivalent to the Michaelis--Menten form, and the swarm interference law to the gamma peak.
We call each group of equivalent functions a family, so the \LibForms{} functions form \LibFamilies{} families, and we count selections by family.
The library contains closed-form expressions with up to five free parameters.
All forms compete on every full curve. The three five-parameter forms also compete on fitting windows with at least eight observations, where their small-sample corrected Akaike information criterion (AICc) is defined (Sec.~\ref{sec:methods:selection}).
We further required a derivable large-$N$ asymptotic class, which specifies what each fitted model predicts beyond the measured window.

Every function is fitted (see Sec.~\ref{sec:methods:fitting}) to every full curve by one pipeline: uniform data cleaning, scale-adaptive initialization, and a two-stage optimization cascade (multi-start trust-region least squares~\cite{branch1999subspace,virtanen2020scipy}, then differential evolution~\cite{storn1997differential} whenever the local stage fails or fits poorly) with a documented repair pass, followed by model selection with the small-sample-corrected Akaike criterion~\cite{akaike1974new,hurvich1989regression,burnham2002model} and its competitive set of runners-up.
All fits are stored in a provenance-tracked archive, and the selections are stress-tested by digitization-noise perturbation, a wild bootstrap, leave-one-out cross-validation, an extrapolation benchmark, and three traffic models whose mean curves are known precisely from repeated runs.
A~fitting window contains all measurements from the smallest observed size up to a chosen cutoff (Sec.~\ref{sec:methods:windows}). We fit each candidate law within that window by local least squares from multiple starting points, then evaluate its predictions at larger measured sizes. For full-curve fits, the pipeline can also fall back on differential evolution, a global optimization method, and reuse parameter estimates saved from previous fits (Sec.~\ref{sec:methods:fitting}).
The corrected AICc, the usual selection criterion, estimates prediction at the measured sizes under an error model and does not score extrapolation or the chosen size.
The criterion extends the information criterion of Akaike~\cite{akaike1974new} by a correction for small samples~\cite{hurvich1989regression} and is widely used to compare fitted forms~\cite{burnham2002model}.

\subsection{Limitations and scope}
\label{sec:intro:limitAndVision}
System scalability is more than the capacity to add and remove components or resources.
Operationally, it is a relationship between scale and performance under a specified scaling protocol.
Performance is not determined by system size $N$ alone: increasing $N$ may simultaneously change workload, spatial extent, density, interaction topology, communication range, bandwidth, per-component resources, or control policy.
Holding the workload fixed while adding processors~\cite{amdahl1967validity}, for example, defines a different experiment from increasing both the workload and the number of processors~\cite{gustafson1988reevaluating}.
Similarly, adding agents at fixed density differs from adding them within a fixed area~\cite{hamann2026swarm,khaluf2017impact}.
Congestion, interference, or instability arises not simply at a particular value of \(N\), but when the chosen scaling path crosses a capacity or stability boundary. Any empirical scalability curve must consequently be interpreted together with what was
varied and what was held constant.

A fitted scalability law describes performance over the observed range of sizes.
When the same functional form fits, for example, both robot throughput and electrolyte conductivity, it reveals a similarity in curve shape.
Establishing a shared mechanism requires independent evidence.
The released corpus, function library, fitting pipeline, three simulated traffic models, and tested reporting workflow provide a reusable foundation for developing and evaluating future theories of scalability.

The longer-term objective is a predictive theory of scalability.
Its central question is which microscopic mechanisms, interaction structures, and resource constraints determine a system's macroscopic universality class, crossover scales, and asymptotic behavior.
We take inspiration from dimensional analysis and similarity theory~\cite{barenblatt1996scaling}, from mechanism-based transport models that hold across domains~\cite{jensen2013optimal}, and from adaptive coarse-grained inference~\cite{daniels2015automated}.
Model selection would then test and parameterize theoretically motivated classes rather than infer mechanisms from curve shape alone.

\section{Results}
In Sec.~\ref{sec:results:coverage}, we ask how many functional forms are
needed to fit the full curves closely, using measurements at all observed
sizes~$N$ (Fig.~\ref{fig:gallery}).
In Sec.~\ref{sec:results:selection}, we examine which families AICc selects and how often other families receive comparable support (Fig.~\ref{fig:wins}).
In Sec.~\ref{sec:results:susceptibility}, we use the interference model to explain why laws that agree at low loads (small system size~$N$) can diverge at larger sizes~$N$ (Fig.~\ref{fig:susceptibility}).
In Sec.~\ref{sec:results:windows}, we test whether laws fitted to partial curves, using only measurements up to a size cutoff, can locate the optimum (Fig.~\ref{fig:windows}).
In Sec.~\ref{sec:results:limits}, we start with the size at which the fitted
law predicts the highest performance. If that size exceeds a specified
limit, such as twice the largest size used for fitting, we recommend the
limit instead. We vary this limit and measure how much performance each
recommendation loses relative to the observed peak
(Fig.~\ref{fig:windows} and Table~\ref{tab:limits}).

\subsection{A few broad forms come close to the best fit on nearly every curve}\label{sec:results:coverage}

\begin{figure}[tp]
  \centering
  \includegraphics[width=\linewidth,height=0.80\textheight,keepaspectratio]{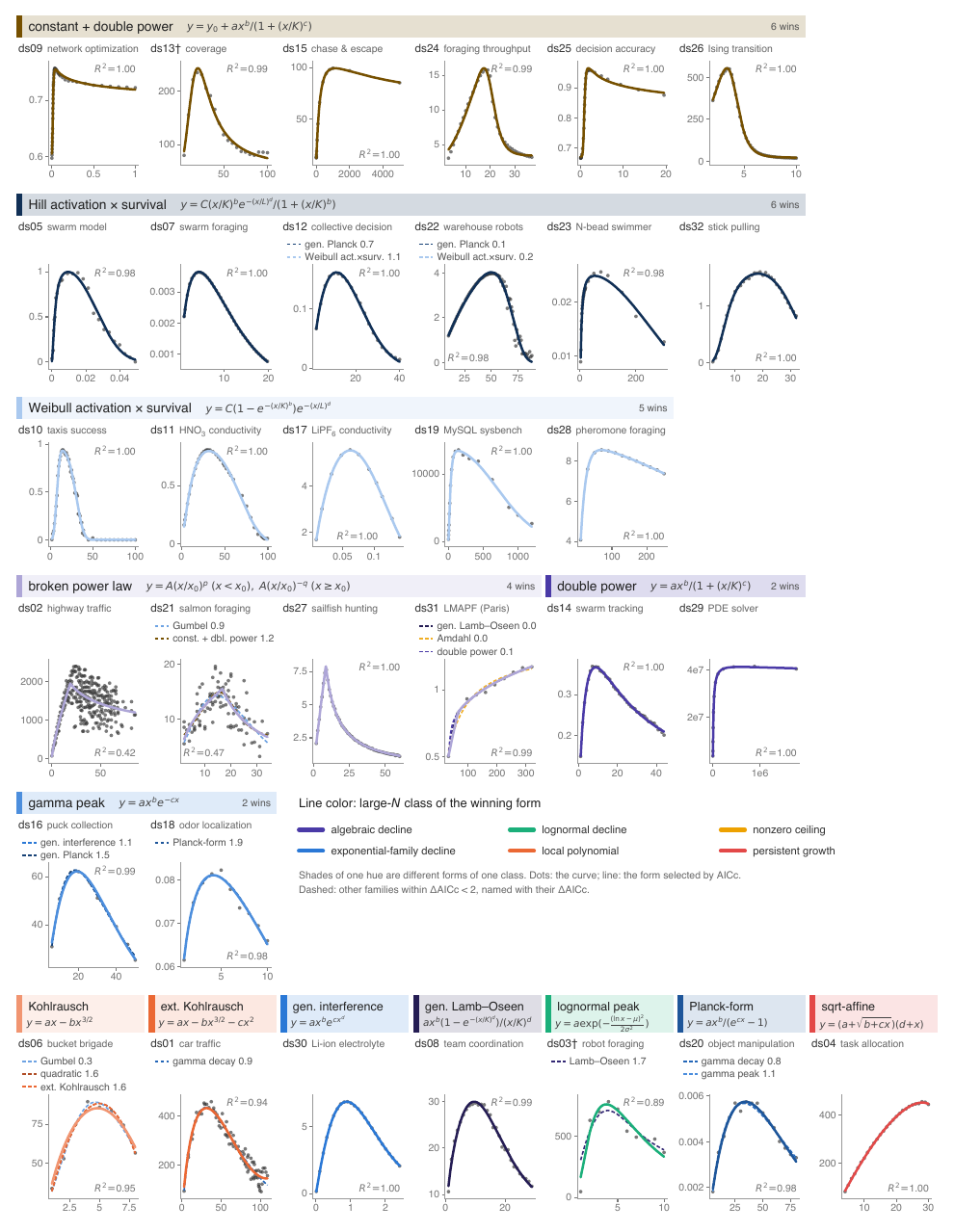}
  \caption{\textbf{One fitting pipeline describes \NBench{} scalability curves from ten fields.}
  Each panel shows one benchmark curve (dots) and the fit selected by AICc (line), fitted to the full curve.
  Panels are grouped by winning family; families are ordered by number of wins, with those with one win last.
  Each panel gives the curve's number, the system, and the winner's \Rsq{} (median over all curves is \MedianRsq).
  Dashed lines: the other families within $\Delta\text{AICc} < 2$ of the winner (its competitive set), named above the panel with their $\Delta\text{AICc}$.
  Line color is the nominal large-$N$ class of the winning form: cool hues decline, gold levels off at a ceiling, warm hues keep growing.
  $\dagger$: plotted on a transformed scale (curve~3 as $1200 - \text{latency}$, curve~13 as $\text{coverage}^2/N$).
  $x$~is the scaled quantity in its own units (e.g., swarm size~$x=N$) and the performance~$y=P(N)$, larger is better.}
  \label{fig:gallery}
\end{figure}

The AICc-selected fits follow most curves closely, though not all (Fig.~\ref{fig:gallery}), and the four-parameter double power law comes within \CovGapTight{} of the best \Rsq{} on \CovDPNear{} of \NBench{} curves.
For each curve, we select the form with the lowest AICc, which rewards a small residual error and charges for every parameter.
The selected fits reach a median \Rsq{} of \MedianRsq.
We call a form near-best on a curve when its \Rsq{} is within \CovGapTight{} of the highest \Rsq{} that any form reaches there.
The line colors of Fig.~\ref{fig:gallery} show whether a form declines, levels off, or keeps growing at large size under its usual parameter signs.

At least one of two broad forms, the double power law and our generalized interference law, is near-best on \CovPairNear{} curves.
The generalized interference law, $y = a x^{b}\exp(c x^{d})$, reduces to the swarm interference law of Hamann~\cite{hamann2013towards} for $d = 1$.
Alone, it is near-best on \CovGHNear{} curves.
In the following, we refer to these two four-parameter forms as the broad forms.
Both laws come from a model in which the outputs of parallel tasks add up.
Interference reduces what a task can produce at a given system size.
The two laws differ in how strongly they assume individual tasks are affected (Sec.~\ref{sec:methods:interference}, Table~\ref{tab:susceptibility}).
The same model gives the generalized Lamb--Oseen law, near-best on \CovGLONear{} curves.
In the extended model, a task succeeds if it has at least one helpful encounter (activation) and no disruptive encounters (survival), as described in Sec.~\ref{sec:methods:activation}.
We model the chance of activation with either a Hill or a Weibull function.
The resulting five-parameter Hill activation--survival and Weibull
activation--survival functions are near-best on \CovHSNear{} and \CovWSNear{}
curves, respectively.
The double power law with a constant (Eq.~\ref{eq:floordoublepower}; ``constant + double power'' in the figures) also has five parameters and is near-best on \CovFDPNear{} curves.
The double power law with an additive constant can be paired with either
the Hill activation–survival function or the Weibull activation–survival function. With either pairing, at least one of the two forms gives a near-best fit on each of the \NBench{} curves.

Two laws, each proposed within one field and each with three parameters, reach fewer curves: the swarm interference law is near-best on \CovHamNear{} and the USL on \CovUSLNear.
However, a comparison by \Rsq{} can favor the broad forms, because they have four parameters against three, and the forms with five parameters even more.
We therefore also count the curves on which a form's AICc is within four units of the lowest AICc.
The double power law reaches this band on \CovDPCSFour{} curves and the generalized interference law on \CovGHCSFour, against \CovHamCSFour{} for the swarm interference law and \CovUSLCSFour{} for the USL~\cite{gunther2008general}.
When the extra parameter is charged for, the double power law therefore stays ahead of the two three-parameter laws, whereas the generalized interference law does not get ahead of the swarm interference law.
The Hill activation–survival function reaches the band on \CovHSCSFour{} curves, the Weibull activation–survival function on \CovWSCSFour{}, the double power law with a constant on \CovFDPCSFour{}, and the generalized Lamb--Oseen law on \CovGLOCSFour{}.

A close fit does not establish that a fitted function is the law governing a dataset.
We examined this distinction using three traffic models outside the \NBench{} benchmark curves: the Nagel--Schreckenberg model~\cite{nagel1992cellular}, its variant with velocity-dependent randomization~\cite{barlovic1998metastable}, and the continuous-velocity model of Krauss~\cite{krauss1998microscopic}.
With \LocAutoReps{} runs per size, we can estimate both mean flow and its sampling uncertainty.
The AICc-selected forms achieve \Rsq{} values between \LocAutoRsqLo{} and \LocAutoRsqHi{}, comparable to those on the benchmark corpus.
Yet even the best weighted fit for each model has a reduced chi-squared of at least $\LocAutoChiLo$ (Supplementary Table~\ref{tab:automata}).
Thus, every library function departs from these mean curves by more than its estimated sampling uncertainty, despite its high \Rsq{}.
Goodness of fit, therefore, establishes descriptive accuracy, not that a function captures the law governing the system.

\subsection{AICc winners vary across curves}\label{sec:results:selection}

\begin{figure}[tp]
  \centering
  \includegraphics[width=\linewidth]{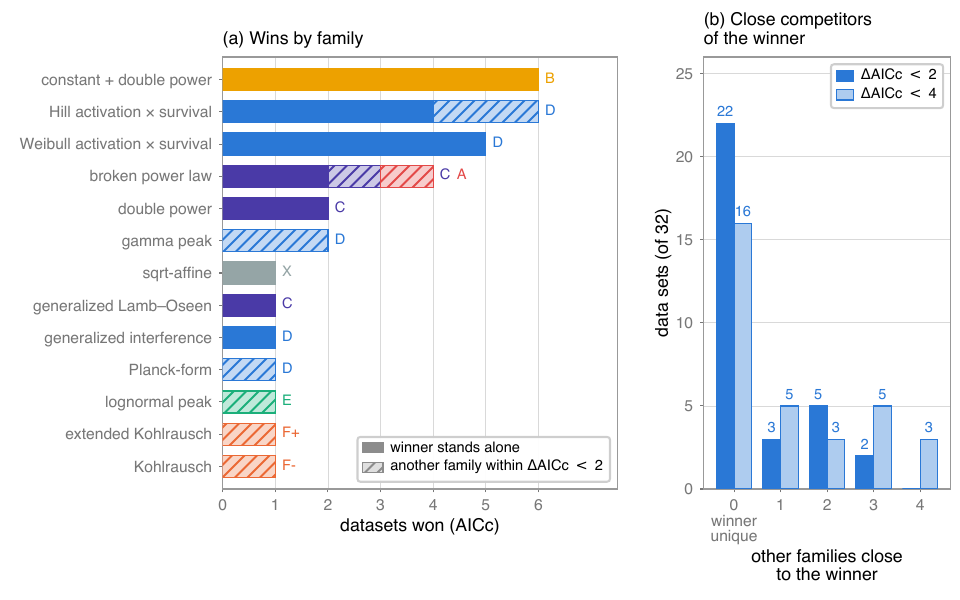}
  \caption{\textbf{No family wins most curves.}
  (a)~AICc wins per family over the \NBench{} curves; \NWinFamilies{} of \LibFamilies{} families win at least once, the most frequent \TopFamilyWins{} times.
  Solid: no other family lies within $\Delta\text{AICc} < 2$ of the winner; hatched: at least one does.
  Color and letter: the large-$N$ class of the winning fit, that is, how the fitted curve continues as $N$ grows without bound (see Methods). A:~persistent growth; B:~nonzero ceiling; C:~algebraic
  decline; D:~exponential-family decline; E:~lognormal decline; F$+$ and F$-$:~local polynomial that diverges to $+\infty$ or $-\infty$; X:~fit undefined beyond a finite~$N$.
  (b)~Number of other families within $\Delta\text{AICc} < 2$ (solid) and $< 4$ (open) of the winner on each curve.}
  \label{fig:wins}
\end{figure}

AICc, which charges for parameters, separates forms that \Rsq{} cannot, and its winners spread over \NWinFamilies{} of the \LibFamilies{} families (Fig.~\ref{fig:wins}a).
The double power law with a constant and the Hill law of activation and survival win most often, but only six curves each.
The Weibull law of activation and survival wins \nw{\CovWSWins} curves, the broken power law \nw{\CovBPWins}, and the double power law \nw{\CovDPWins}.

Following a common rule of thumb~\cite{burnham2002model}, we define the
competitive set as the winner and any other family whose AICc is less
than two units above the winner's. The winner stands alone on
\CSUnique{} of \NBench{} curves. On the remaining curves, the set contains
one to \nw{\CSMaxRivals} additional families (Fig.~\ref{fig:wins}b).
With a four-unit cutoff, the winner stands alone on \CSUniqueFour{} curves.

We ask whether selection is at least stable, and the winning family stayed the same on \JitRobust{} curves under jitter, \BootConfident{} under a wild bootstrap, and \LooAgree{} under leave-one-out.
For jitter and the wild bootstrap, we count a winner as stable when its family is selected again in at least \LocStablePct\,\% of the refits (Sec.~\ref{sec:methods:statistics}).
On many curves, the winner changed under perturbations of this size.

\subsection{Similar low-load fits can disagree on the optimum}\label{sec:results:susceptibility}

We adapt frailty models from survival analysis~\cite{vaupel1979impact,balan2020tutorial} to describe how interference reduces the combined output of parallel tasks.
The model gives $P(N) = aN^b \mathcal{L}_Z(u)$, where $aN^b$ is performance without interference and $u = (N/K)^d$ is the interference load.
The retained fraction $\mathcal{L}_Z(u) = \mathrm{E}[e^{-uZ}]$ averages across tasks, with $Z$ measuring how strongly each task is affected (Sec.~\ref{sec:methods:interference}, Eq.~\ref{eq:laplace}).
Constant susceptibility gives our generalization of the swarm interference law, exponential susceptibility recovers the existing double power law, and uniform susceptibility gives our generalization of the Lamb--Oseen profile (Table~\ref{tab:susceptibility}).
This common derivation explains why laws that agree at low loads can predict different optima. We show this divergence in the benchmark and prove that, within the model, measurements over a finite range cannot guarantee a finite optimum at any positive measurement tolerance.

\begin{figure}[tp]
  \centering
  \includegraphics[width=\linewidth]{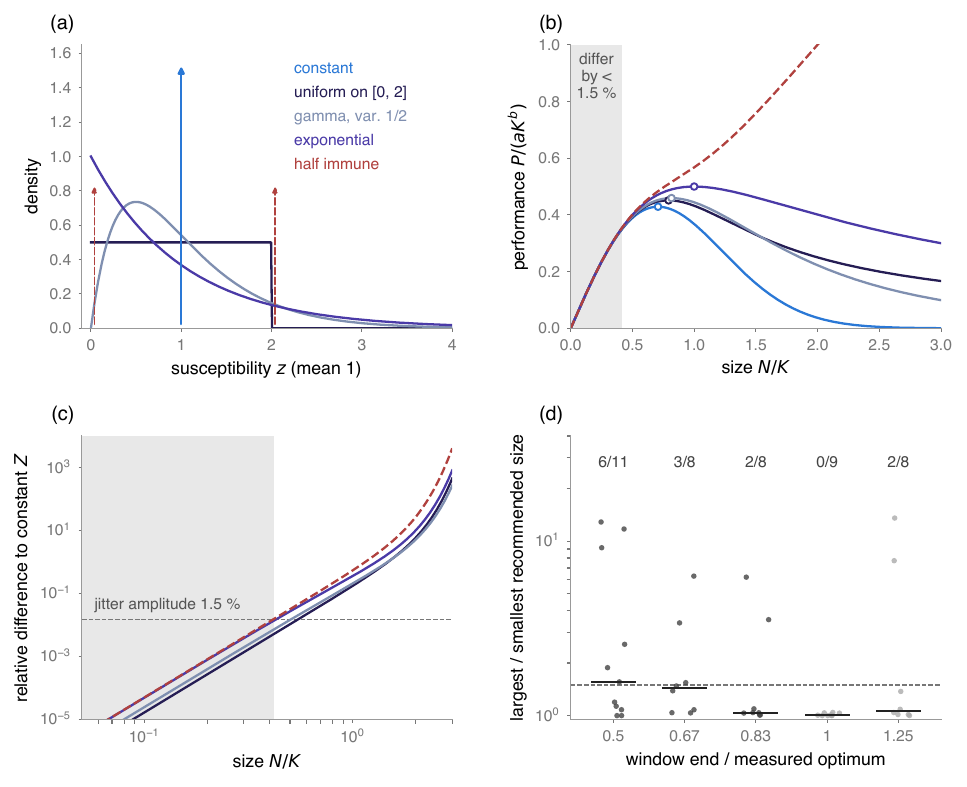}
  \caption{\textbf{Laws of one interference model agree at low load and disagree beyond it.}
  (a)~Five distributions of susceptibility with mean one: constant (arrow), uniform on $[0, 2]$, gamma with variance $1/2$, exponential, and half of the tasks immune (point masses of $1/2$ at $0$ and $2$, dashed).
  (b)~The functions they give, $P = aN^{b}\mathcal{L}_Z\bigl((N/K)^{d}\bigr)$ with $b = 1$ and $d = 2$; circles mark the optima.
  The shaded region marks sizes at which the largest of the five predictions exceeds the smallest by less than \JitLevelPct\,\%.
  (c)~Relative difference of each function to the function of a constant susceptibility; at low load it grows as $\mathrm{Var}[Z]\,u^{2}/2$, that is, as $N^{4}$.
  Dashed: \JitLevelPct\,\%.
  (d)~Benchmark: on the peak-relative windows on which the generalized interference law, the double power law, and the generalized Lamb--Oseen law reach training AICc values within two units of each other (other forms often have a lower AICc), the ratio of the largest to the smallest size they recommend, by where the window ends relative to the measured optimum.
  Dark: windows ending before the optimum; bars: medians; numbers: windows with a ratio above 1.5 (dashed line).
  A~function still rising at the end of the full curve is counted at the largest measured size.}
  \label{fig:susceptibility}
\end{figure}

The model explains how nearly identical predictions at low loads can diverge at larger sizes.
For susceptibility distributions with a finite third moment, we get
\begin{equation} \log P(N) = \log a + b\log N - \mathrm{E}[Z]\,u + \frac{\mathrm{Var}[Z]}{2}\,u^{2} + O(u^{3}) \label{eq:cumulants}
\end{equation}
(by expanding the logarithm of Eq.~\eqref{eq:laplace} in the load).
For fixed $a$, $b$, $K$, and $d$, distributions with the same mean susceptibility give the same first-order term. Differences in variance first appear at order $u^2$.
Figure~\ref{fig:susceptibility} illustrates this with five distributions of mean one at $b = 1$ and $d = 2$.
Up to $N = 0.41\,K$, the largest prediction exceeds the smallest by less than 1.5\,\%.
Four of the five curves peak at sizes between $\SuscOptLo\,K$ and $\SuscOptHi\,K$.
At $N = 3K$, exponentially distributed susceptibility predicts \SuscRatioThree{} times the performance predicted by constant susceptibility.
The fifth curve, in which half the tasks are immune to interference, predicts a factor of $4{,}052$ and continues to grow without bound.
Its susceptibility distribution assigns zero to half the tasks and two to the other half, giving it the same mean and variance as the exponential distribution.
Agreement through the second order at low load, therefore, leaves open whether performance has a finite optimum.

\medskip\noindent\textbf{Proposition (no guaranteed optimum).}
\textit{Consider any performance curve of the parallel-task interference model (Eq.~\eqref{eq:laplace}) that attains a finite global maximum.
For any finite upper size and any positive relative tolerance, another curve in the same model agrees with the original within that tolerance at every positive size up to the upper size, yet grows without bound as size increases.}

\noindent The construction assigns a small share of the output before interference to tasks that are immune to interference. This share can be small enough to stay within the tolerance over the measured range. Its contribution grows without bound as size increases, so total performance does too (see proof in Sec.~\ref{sec:methods:interference}).

A measured decline, therefore, leaves open the possibility of renewed growth at larger sizes. A~known largest feasible size bounds the search. A~justified assumption that performance rises to a single peak and then declines lets us use a measured rise and fall to bracket that peak.

We asked how far apart the recommended sizes can be when the three forms fit the same observations about equally well. We set the window cutoffs relative to the observed optimum (Sec.~\ref{sec:methods:windows}) and retained windows in which the three training AICc scores were less than two units apart (\SuscEqN{} of \SuscBenchWindows{} windows). The best of the three trailed the overall winner by a median of \SuscEqBehindMed{} AICc units. Among the retained windows, the median ratio of the largest to the smallest recommended size was \SuscHalfMedRatio{} when the cutoff was half the observed optimal size and \SuscLaterMedRatio{} when the window included the optimum (Fig.~\ref{fig:susceptibility}d). The ratio exceeded 1.5 in \SuscEqBeforeSplit{} of \SuscEqBeforeN{} windows ending before the optimum and \SuscEqLaterSplit{} of \SuscEqLaterN{} windows that included it. These counts are descriptive because windows from the same curve share observations.

\subsection{Extrapolation beyond the measured window}\label{sec:results:windows}

\begin{figure}[tp]
  \centering
  \includegraphics[width=\linewidth]{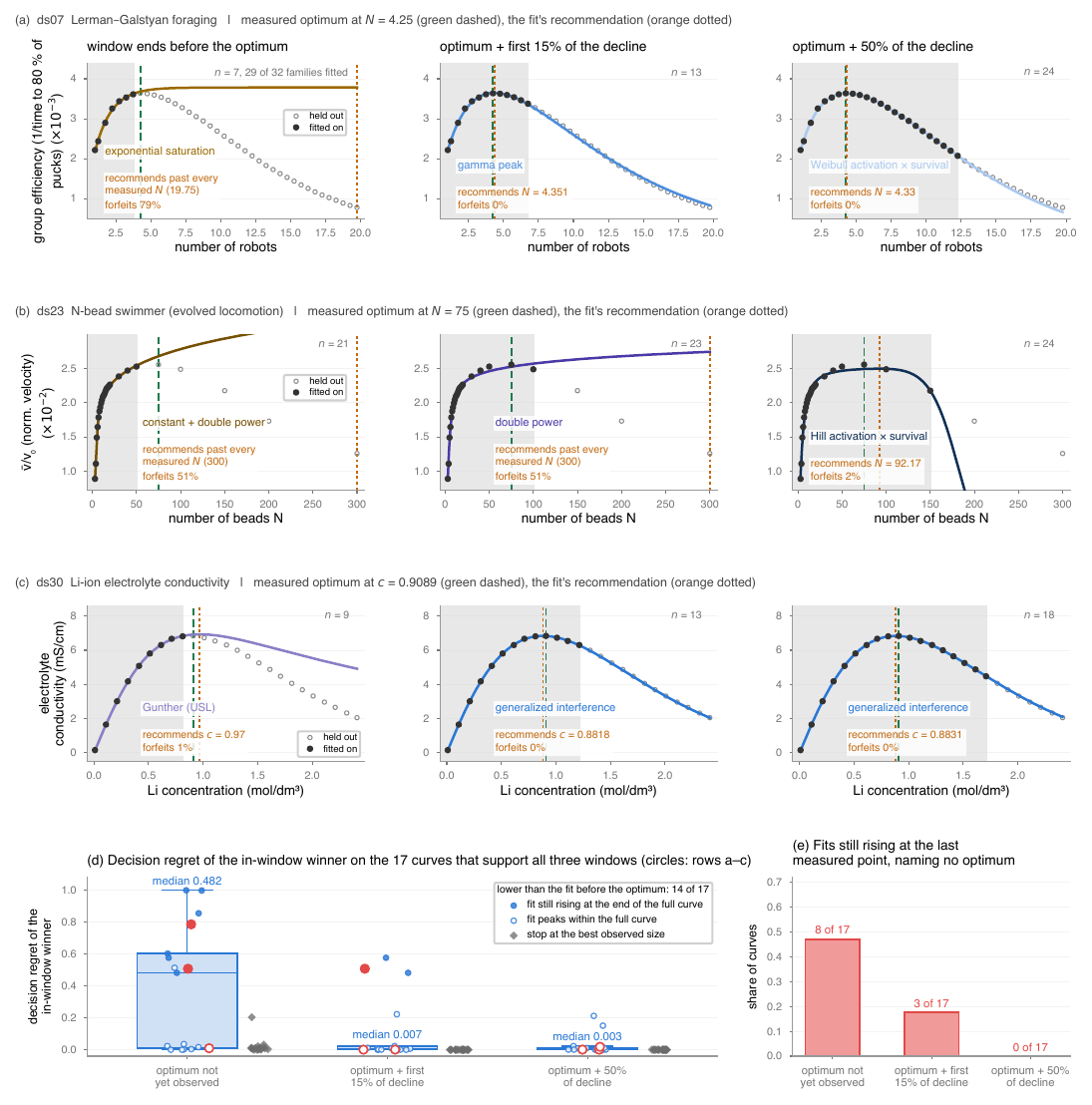}
  \caption{\textbf{Fits still rising at the end of the full curve recommend sizes far past the optimum.}
  (a--c)~Three benchmark curves (a, robot foraging; b, an evolved multi-bead swimmer; c, the conductivity of a Li-ion electrolyte), each fitted on three windows (shaded): ending at the last point before the measured optimum; the optimum plus the first \WinTailA{} of the post-peak observations; the optimum plus \WinTailB.
  The fit selected on each window is drawn over the full curve with its recommended size (orange) and the measured optimum (green); points outside the window are open circles.
  In a and b the fit on the first window is still rising at the end of the full curve; in c, it peaks just beyond the window.
  (d)~Regret, the share of the optimal performance lost at the recommended size, searched up to the end of the full curve, on the {\WinPairedN{}} curves that allow all three windows.
Filled circles: fits still rising at the end of the full curve; open circles: fits that peak within it (exploratory split); ringed: the curves of panels a--c; gray diamonds: operating at the best measured size in the same window, zero by construction once the window contains the optimum.
  Capping the recommendation at a multiple of the window's largest size lowers the filled circles.
  (e)~Share of the same curves whose fit is still rising at the end of the full curve.
  Windows hold at least seven points; curves without a performance direction are excluded.}
  \label{fig:windows}
\end{figure}

We fit each candidate form using only the observations within the
fitting window (shaded in Fig.~\ref{fig:windows}a--c). We evaluate
forecasts at the larger measured sizes (open circles).
We cut windows in three ways: fixed-fraction cuts at \LocCutsPct\,\% of the measured range (\IWCells{} windows on \IWDatasets{} curves), peak-relative cuts (\RegPCells{} windows on \RegPDatasets{} curves), and the three-window design of Fig.~\ref{fig:windows} (\WinPairedN{} curves).
The curve optimum is the size with the largest measured performance on the full curve, and a window ends before the optimum when its last point lies below this size.

Of the three window designs, only cuts at fixed fractions of the measured range are defined without reference to the observed optimum.
The other two use its location. Peak-relative cuts set a cutoff at a fixed multiple of the size at the optimum. The window ends at the last measurement at or below that cutoff.
The three-window design places one endpoint before the optimum and two after it (Fig.~\ref{fig:windows}a--c).
These two designs require information unavailable when the optimum lies beyond the measured range.
They therefore serve as retrospective diagnostics of where fits fail, rather than as prospective sampling plans.

On \IWBeatsMedian{} of \IWCells{} fixed-fraction windows, the family selected by AICc among those producing finite forecasts predicted the held-out points more accurately than the median candidate family (Sec.~\ref{sec:methods:decisions}).
Of these \IWCells{} windows, \LocIWPastN{} ended past the observed optimum, so the comparison mainly tests forecasts of a decline that had already begun.

To choose a recommended size, we first find where the fitted curve
predicts its highest performance over the full measured size range.
If that size exceeds the search limit, we use the limit instead.
Our reference limit is twice the largest size used for fitting,
up to the largest measured size (Sec.~\ref{sec:methods:decisions}).

Regret is the fraction of the observed peak performance lost at the
recommended size (Fig.~\ref{fig:windows}a--c). For comparison, we score
the \emph{window best}, the size with the highest measured performance
within the fitting window, in the same way (gray diamonds in
Fig.~\ref{fig:windows}d).

\subsection{Performance at the recommended size}\label{sec:results:limits}

When the fitting window ended one measurement before the observed optimum,
median regret rose from \pctd{\RobWinBeforeCapOneFit} at the window's end
to \pctd{\RobWinBeforeCapTwoFit} at twice the largest size used for fitting
and \pctd{\RobWinBeforeCapFullFit} at the largest measured size
(Table~\ref{tab:limits}). At the widest limit, the median conceals two
groups. Of the \RobWinBeforeN{} fits, \nw{\RobWinBeforeLargeLossN} lost
at least \pct{\LocLargeLossMin} and the other \nw{\LocSmallLossN} lost
at most \pctd{\LocSmallLossMax}. The 95\,\% bootstrap interval for the
median was \pct{\RobWinBeforeCILo} to \pct{\RobWinBeforeCIHi}.

The peak-relative windows ending before the optimum showed a different
pattern. Median regret fell from \pctd{\RobPBeforeCapOneFit} at the
window's end to \pctd{\RobPBeforeCapTwoFit} at twice the largest fitted
size, then rose to \pctd{\RobPBeforeCapFullFit} at the largest measured
size. We chose the search limits after inspecting the initial results,
so this comparison is exploratory.

The largest losses occurred when the fitted curve was still rising at the
largest measured size. For these fits, the search limit sets the
recommendation. In the three-window design, \RobWinBeforeBCN{} of the
\RobWinBeforeN{} first-window fits were still rising
(Fig.~\ref{fig:windows}d). Their median regret rose from
\pctd{\RobWinBeforeCapOneBC} at the window's end to
\pctd{\RobWinBeforeCapFullBC} at the largest measured size.
Of these \RobWinBeforeBCN{} fits, \PkcWinRisingNeverPeak{} used forms
that cannot peak for any admissible parameters. We grouped the fits
after inspecting the results, so this comparison is descriptive.

\begin{table}[tp]
  \centering
  \caption{\textbf{Median regret on windows ending before the observed
  optimum.} Search limits are expressed as multiples of the largest
  size used for fitting, up to the largest measured size. ``Still rising''
  includes fits whose recommendation reaches the largest measured size
  under the widest limit. The three-window design contributes
  \RobWinBeforeN{} windows (\RobWinBeforeBCN{} still rising), and the
  peak-relative design contributes \RobPBeforeN{} windows
  (\RobPBeforeBCN{} still rising). The window best is the same at every
  search limit.}
  \label{tab:limits}
  {\small
  \begin{tabular}{l r r r r}
  \toprule
   & \multicolumn{2}{c}{Three-window design}
   & \multicolumn{2}{c}{Peak-relative cuts} \\
  Search limit & All fits & Still rising & All fits & Still rising \\
  \midrule
  Window's end
    & \pctd{\RobWinBeforeCapOneFit} & \pctd{\RobWinBeforeCapOneBC}
    & \pctd{\RobPBeforeCapOneFit} & \pctd{\RobPBeforeCapOneBC} \\
  One and a half times
    & \pctd{\RobWinBeforeCapOneHalfFit} & \pctd{\RobWinBeforeCapOneHalfBC}
    & \pctd{\RobPBeforeCapOneHalfFit} & \pctd{\RobPBeforeCapOneHalfBC} \\
  Twice
    & \pctd{\RobWinBeforeCapTwoFit} & \pctd{\RobWinBeforeCapTwoBC}
    & \pctd{\RobPBeforeCapTwoFit} & \pctd{\RobPBeforeCapTwoBC} \\
  Three times
    & \pctd{\RobWinBeforeCapThreeFit} & \pctd{\RobWinBeforeCapThreeBC}
    & \pctd{\RobPBeforeCapThreeFit} & \pctd{\RobPBeforeCapThreeBC} \\
  Four times
    & \pctd{\RobWinBeforeCapFourFit} & \pctd{\RobWinBeforeCapFourBC}
    & \pctd{\RobPBeforeCapFourFit} & \pctd{\RobPBeforeCapFourBC} \\
  Largest measured size
    & \pctd{\RobWinBeforeCapFullFit} & \pctd{\RobWinBeforeCapFullBC}
    & \pctd{\RobPBeforeCapFullFit} & \pctd{\RobPBeforeCapFullBC} \\
  \midrule
  Window best & \multicolumn{2}{c}{\pctd{\RobWinBeforeObs}}
              & \multicolumn{2}{c}{\pctd{\RobPBeforeObs}} \\
  \bottomrule
  \end{tabular}}
\end{table}

When the window ended one measurement before the optimum, the window
best had lower regret than the fit capped at twice the window on
\RobWinBeforeCapTwoCurvesObsBetter{} of \RobWinBeforeCapTwoCurvesN{}
curves (two-sided exact sign test, $p = \RobWinBeforeCapTwoSignP$).
This window design gives baseline access to measurements just
before the observed peak. On the peak-relative cuts, the capped fit did
better on \RobPBeforeCapTwoCurvesFitBetter{} of
\RobPBeforeCapTwoCurvesN{} curves ($p = \RobPBeforeCapTwoSignP$).
It also did better on both eligible fixed-fraction curves.

In an exploratory check, we excluded the \PkcNeverPeakN{} forms that
cannot peak. At the widest limit in the three-window design, median
regret fell to \pctd{\PkcWinCapFullFit}, although only
\PkcWinCapFullBetter{} curves improved ($p = \PkcWinCapFullSignP$).
In a separate check on three traffic models, we used independent
simulation runs to score the recommendations (Sec.~\ref{sec:trafficsim}).
At the widest limit, the window best lost a median \pct{\RepPreObs}
of peak performance and the fitted recommendation lost
\pct{\RepPreFitted}.

\section{Discussion and Conclusion}

Given the diversity of the systems and mechanisms represented in our benchmark, it is remarkable that just two functional forms suffice to achieve a near-best fit on all \NBench{} curves across ten fields.
The double power law with an additive constant achieves this coverage when paired with either the Hill or the Weibull activation--survival function.
Even the simpler four-parameter double power law and generalized interference law together achieve a near-best fit on \CovPairNear{} curves.
This gives us a compact way to compare scalability across systems as different as road networks, electrolytes, and animal collectives.

We also connect several of these forms through a model of interference among parallel tasks.
Changing how strongly individual tasks are affected gives different system-level curves.
The model explains how these curves can agree over the measured range and yield different predictions at larger sizes.
By measuring the performance attained at each recommended size, the benchmark makes those differences consequential and gives future work a concrete test.
Can measurements of interference, coordination, or resource use within a system help us predict where its performance peaks?

\paragraph{A close fit does not locate the optimum.}
In our windows, AICc selection did not supply the information about larger sizes, which may have to come from more measurements or from knowledge of the system.
Knowing that performance will eventually decline is one example: in our exploratory check, leaving out the forms that cannot peak lowered the loss on \nw{\PkcWinCapFullBetter} of the \RobWinBeforeN{} curves of the three-window design.
For the interference model, the limit is one of principle: without knowledge from outside the data, measurements with any error cannot exclude a better performance at some larger size (Sec.~\ref{sec:results:susceptibility}).
Eight of the nine large losses occurred when the fitted curve was still rising at the largest measured size, making the recommendation depend directly on the search limit.
The remaining fit predicted an interior optimum but still lost 51.4\,\% of peak performance.
An experimenter does not know how close to the optimum a window ends, so we cannot give one rule for all windows.

Across window positions, the presence of the optimum, the extrapolation distance, and the number of points change together, so comparing positions cannot determine which drives the loss.
We measure the extrapolation distance as the ratio of the full curve's largest size to the window's largest size.
On the peak-relative cuts, its median is \RegPreLadderDist{} for windows before the optimum and \RegPostPeakDist{} for windows past it.

\paragraph{Implications for using a fitted law.}
First, we suggest limiting extrapolation. For windows ending before the optimum, extending the limit from twice the largest fitted size to the end of the full curve increased median regret in both retrospective designs (Table~\ref{tab:limits}).
The limit that minimized median regret differed between designs.
Second, where possible, measure beyond the suspected optimum. With a few points past the optimum, median regret was low under every limit.
Third, report all families within two AICc units of the winner. They may imply different optima despite fitting the measurements almost equally well.

\paragraph{Performance optimum and design optimum.}
Our benchmark evaluates the size at which this performance is highest.
Choosing a design optimum additionally requires weighing the value of performance against the cost of scale, information that our corpus does not provide.
Different objectives can therefore favor different scales in the same system.
For example, total coverage and coverage per robot need not peak at the same group size.

\paragraph{Scope and limitations of the benchmark.}
The corpus was chosen for peaked curves, is mostly digitized and partly shaped the library, so its pooled numbers describe these \NBench{} curves rather than a population of systems.
We collected curves that show a decline and do not study here how common such curves are.
For most benchmark curves, replicate-level observations are unavailable, limiting our ability to detect bimodal performance regimes at the same system size.
Just above the optimum of our automaton with velocity-dependent randomization, most runs ended either in free flow or in a jam, so the fitted mean lies between two groups of runs and describes neither, as known from robot swarms~\cite{Kuckling2024}.
In addition, the horizontal axes differ in kind, from group sizes to concentrations.
Mean performance can be misleading when repeated runs fall into different regimes.
Kuckling et al.\ show that near a critical system size, multi-robot performance can separate into near-optimal and near-minimal phases (bimodal distribution of performances), such that the mean represents neither a typical outcome nor the probability of system breakdown~\cite{Kuckling2024}.
Here, mean values are appropriate because our objective is to compare the functional forms of published performance-versus-scale curves, for which replicate-level distributions are often unavailable.

\paragraph{Shape, not meaning.}
We found little evidence that datasets from the same domain tend to select the same function family ($p=\SemDomainP$).
Grouping curves by shape gave little evidence of an association either ($p=\SemShapeP$).
Nevertheless, some families fit similar shapes across unrelated fields: the double power law with a constant describes curves from robot swarms, a network, and the Ising model, and the Weibull law of activation and survival curves from electrolytes, a database benchmark, and foraging.
With only \NBench{} datasets and \NWinFamilies{} winning families, these comparisons cannot establish whether domain or shape better predicts model selection.
They illustrate that a shared fitted form need not imply a shared mechanism.

\paragraph{Towards a predictive science of scalability.}
The recurrence of similar performance curves across disciplines raises the question of whether their macroscopic behavior can be predicted from a small number of microscopic properties.
The double power law and the generalized interference law illustrate this opportunity.
On all \CovBothN{} curves for which both forms achieve a near-best fit, the fitted double power law predicts an algebraic decline, whereas the fitted generalized interference law predicts a decline faster than any power law.
Our model of heterogeneous interference offers a possible explanation for this difference.
If all tasks are equally susceptible to interference, performance declines rapidly as the load increases.
If susceptibility follows an exponential distribution, tasks that are only weakly affected continue to contribute to performance even at high loads, resulting in a much slower decline.
Measurements at low loads can barely distinguish these two cases (Eq.~\ref{eq:cumulants}, Fig.~\ref{fig:susceptibility}).

This observation suggests a different approach to extrapolation.
Measuring the exposure of individual tasks to interference, for example, the time robots spend in shared zones, could help identify the distribution of susceptibility before the decline becomes apparent in the aggregate performance.
Such microscopic measurements could constrain the choice of functional form and its parameters~\cite{hamann2021scalability}.
They could also reveal which properties of a system an engineer should modify to improve its scalability.

A longer-term objective is to identify universality classes of scalability based on shared microscopic mechanisms, interaction structures, and resource constraints~\cite{barenblatt1996scaling}.
Establishing such classes will require measurements across a wide range of scales, replicate-level uncertainties, and controlled experiments that isolate individual mechanisms.
A predictive theory should explain when performance peaks, how rapidly it declines, and how changes to the underlying system shift the optimum.
It should also identify which additional measurements can distinguish competing explanations that agree over the observed range~\cite{daniels2015automated}.
The benchmark and the simulated traffic models introduced here provide a common experimental basis for developing and testing such a theory.

\section{Methods}

\subsection{Corpus and provenance}\label{sec:methods:corpus}
\label{sec:corpus}

The corpus contains \NBench{} datasets of performance against scale.
We digitized \LocCorpusDigitized{} curves from figures and transcribed the nitric acid conductivity data from Table~5 of Haase et al.~\cite{src13}.
One curve, the throughput on one map of a benchmark for lifelong multi-agent path finding (LMAPF), was supplied by the benchmark's authors~\cite{jiang2026lmapf}.
We generated one curve by rerunning the stick-pulling experiment of Ijspeert et al.~\cite{ijspeert2001collaboration} in the robot simulator
ARGoS~\cite{pinciroli2012argos}.
This curve gives the collaboration rate of 2 to 32 robots, averaged over 120 runs and taken at the best gripping time for each group size. Of the \NBench{} datasets, 22 come from simulations, six from experiments, and four from models.
Supplementary Table~\ref{tab:master} summarizes the datasets, their origins, and the fitting results.
Supplementary Table~\ref{tab:axes} lists the scaled quantity, performance measure, and any transformation applied before fitting for each curve.

To estimate the digitization error, we digitized one published figure twice, once with our automated procedure and once by a person.
The two traces differed by \DigiRMS\,\% of the y-range (root mean square), which calibrates extraction from that figure only.
For two independent traces with equal error, the difference corresponds to an error of \DigiPerTrace\,\% per trace.
By marker type, the error ranged from \DigiMarkerLo\,\% to \DigiMarkerHi\,\%.

A curve counts as retrograde when the mean of its last three points lies more than a quarter of its range below its maximum.
By this criterion, \NRetro{} curves are retrograde, \NMild{} decline mildly (between \LocMildThreshold{} and \LocRetroThreshold{} of the range), and \NSat{} level off.
On \nw{\NRetroDerived} further curve the decline appears only in a derived performance measure, and we do not count it as retrograde.
The source of this curve reports the coverage $C$ reached by $N$ robots, which rises monotonically, and we fit $C^2/N$, the coverage multiplied by the coverage per robot.

The decision analyses use only curves whose y is a performance, either larger-is-better or a latency with a declared inversion.
Dataset~3 on robot foraging reports a latency $\ell$.
We fit it as a constant minus the latency and compute its regret on the latency itself, as $1 - \ell(x^{*})/\ell(\hat{x})$, which does not depend on the constant.

Each analysis uses the curves that meet its conditions, from all \NBench{} for description to the \WinPairedN{} that support every window of Fig.~\ref{fig:windows}.
A~curve drops out of an analysis when it has too few points for a window, no point past the optimum, or no performance direction.
Two retrograde curves lack a regret on the fixed-fraction cuts and therefore drop out of the comparison of overshooting and undershooting.

\subsection{Function library}
\label{sec:functionLibrary}

We fit data using a library of potential scalability law functions.
The library contains \LocFormsLit{} functions from the literature or direct generalizations of it, and \nw{\LocFormsSR} found by symbolic regression, one of them on a corpus curve (see Table~\ref{tab:formulas}).
A~second search tool suggested \nw{\LocFormsEq} more, which we describe below.
We derived \nw{\LocFormsDerived} further functions from models of tasks that lose output to interference (next two subsections).
The functions have one to \nw{\LocFormsMaxK} parameters and come from computing, swarm robotics, biology, chemistry, physics, and statistics.
The double power law is known as a luminosity function in astronomy~\cite{hopkins2007observational}, as a special case of the broken neural scaling law~\cite{caballero2023broken}, and, with a linear numerator, as a stock-recruitment curve~\cite{shepherd1982versatile}.
The generalized interference law is our generalization of the swarm interference law~\cite{hamann2013towards} and has, for $a > 0$, $b > -1$, $c < 0$, and $d > 0$, the form of the generalized gamma density without its normalization~\cite{stacy1962generalization}.
The Kohlrausch form follows from Kohlrausch's square-root law for the molar conductivity of an electrolyte, $\Lambda = \Lambda_0 - K\sqrt{c}$~\cite{kohlrausch1900quadratwurzel,onsager1927theorie}: the conductivity $\Lambda c$ is $a x - b x^{3/2}$ for the concentration $x = c$.
The law holds for dilute solutions, so the maximum of this form at high concentration extends it beyond its range.
The Lamb--Oseen form is the azimuthal velocity of a viscous line vortex that decays in time, $v(r) = \Gamma\,(1 - e^{-r^2/4\nu t})/(2\pi r)$, taken at a fixed time $t$, with $x = r$, $a = 1/(4\nu t)$ and $b = 2\pi/\Gamma$.
Hamel derived self-similar decaying solutions that contain the factor $e^{-r^2/4\nu t}$ and lead to this profile~\cite[Sec.~13]{hamel1917spiral}, but Oseen gave the profile in the form we use~\cite{oseen1912wirbel}.

The two symbolic-regression functions are hand reductions of expressions that a genetic-programming search (PySR 1.5.10~\cite{cranmer2023pysr}) evolved on single curves.
The search ran on \nw{\LocSRCorpus} corpus curves and \nw{\LocSRSim} simulated systems outside the corpus, with \nw{\LocSRSeeds} seeds and \LocSRIter{} iterations each.
Each run was deterministic, and the candidates of a curve were the expressions on the Pareto fronts of its \nw{\LocSRSeeds} runs.
Expressions use arithmetic, powers, exponentials, logarithms, and square roots in at most \LocSRSize{} nodes, with exponents of at most three nodes.
We kept only the expression's structure: its constants became free parameters, at most \nw{\LocSRMaxK}, and our pipeline refitted it.
Where the refit had a lower AICc than the library's best function, we reduced the expression by hand to its simplest form.
Two reductions kept the lower AICc: the sqrt-affine and the double Gompertz function.
The sqrt-affine function was found on curve~\LocSRCurve{} and is the AICc winner there (Fig.~\ref{fig:gallery}).

We repeated the search with a second tool, EqFind 0.1.1~\cite{eqfind2026}, on the 19 corpus curves that have at least 24 points, the smallest number this tool accepts.
We refitted its expressions with our pipeline in the same way.
On some curves, two shapes that the library lacked gave a much lower AICc, and we added a simple form of each.
The first is the broken power law,
\begin{equation}
  y = \begin{cases}
    A\,(x/x_0)^{p} & \text{for } x < x_0\;,\\
    A\,(x/x_0)^{-q} & \text{for } x \ge x_0
  \end{cases}\;,
  \label{eq:brokenpower}
\end{equation}
with $A, x_0 > 0$. It switches abruptly from one power law to another at the size $x_0$, so its peak can be sharp.
For $p = q = 1$, it is $y = \min(ax, b/x)$: performance grows linearly until a fixed total is shared among all units.
The second form adds a constant to the double power law,
\begin{equation}
  y = y_0 + \frac{a x^{b}}{1 + (x/K)^{c}}\;, \qquad y_0 \ge 0\;,
  \label{eq:floordoublepower}
\end{equation}
and describes systems whose performance does not start from zero.
For $y_0 = 0$, it is the double power law.
The tool suggested a quotient with an arctangent, which we replaced with the second form, an extension of a function already in the library.

Two pairs of functions are the same model under a change of parameters, so they form one family each, scored by the better of its two functions.
The swarm interference law and a gamma-shaped peak (a~power law times an exponential decay) differ only in the sign convention of one parameter, and Amdahl's law equals the Michaelis--Menten function.
A~family's AICc is the lower AICc of its two functions, which can differ because their parameter bounds differ.
The merged interference family wins {\GammaPeakWins{}} datasets and is alone in the competitive set on none of them.
Note that the generalized interference law contains it as a special case.

We assign each fit a large-$N$ class, the behavior of the fitted curve as the size $N$ grows without bound, from growth and saturation to several kinds of decline.
The six classes are persistent growth, a nonzero ceiling, algebraic decline to zero, exponential-family decline, lognormal decline, and a local polynomial.
A~local polynomial has no finite limit: depending on the signs of its fitted parameters, it diverges to $-\infty$ or to $+\infty$ (F$-$ and F$+$ in Fig.~\ref{fig:wins}a).
One further case arises only for fitted parameters: the sqrt-affine function with $c < 0$ is undefined beyond a finite size and has no large-$N$ limit (X in Fig.~\ref{fig:wins}a).
We determine the class from the signs of the fitted parameters and the order of the fitted exponents, and never from the size of a term over the measured range.
For \ClassByFit{} of the \LibForms{} functions, the class depends on the fitted parameters, and for the others, the parameter bounds fix it.
We call the class under the usual parameter signs the nominal class (colors of Fig.~\ref{fig:gallery}) and the class of the fitted parameters the realized class (colors of Fig.~\ref{fig:wins}a).

\subsection{Four laws from heterogeneous interference}\label{sec:methods:interference}

The double power law and the generalized interference law follow from a common model of parallel tasks, where susceptibility measures how strongly interference reduces the output of an individual task at a given load.
The same model gives the generalized Lamb--Oseen law, and its variant for tasks done one after another gives the generalized Planck law.
Let $aN^{b}$ be the performance without interference and $u = (N/K)^{d}$ a dimensionless interference load with scale $K$ and exponent $d$, all four parameters positive.
A task with susceptibility $z \ge 0$ keeps the fraction $e^{-zu}$ of its rate.
The susceptibility can measure exposure, such as the time a robot spends in shared zones relative to a reference trip.
It can also measure sensitivity: if conflicts arrive as a Poisson process with mean $\gamma u$ and each spoils a task with probability $r$, the task survives with probability $e^{-\gamma r u}$, so that $z = \gamma r$.
If the outputs of parallel tasks add, and $F_Z$ is the distribution of susceptibility with each task weighted by its output without interference, then
\begin{equation}
  P(N) = aN^{b}\,\mathcal{L}_Z(u), \qquad
  \mathcal{L}_Z(u) = \mathrm{E}\bigl[e^{-uZ}\bigr] = \int_{[0,\infty)} e^{-uz}\,\mathrm{d}F_Z(z)\;,
  \label{eq:laplace}
\end{equation}
the Laplace transform of $F_Z$.
In survival analysis, $Z$ is called a frailty, an unobserved multiplier of an individual's hazard, and $\mathcal{L}_Z$ of the cumulative hazard is the survival of a heterogeneous population~\cite{vaupel1979impact,balan2020tutorial}.
The same construction is known in two other fields.
In chip production, $Z$~is the density of defects, $u$~the chip area, and $\mathcal{L}_Z(u)$ the share of working chips~\cite{murphy1964costsize}.
In population biology, animals that share a site produce no offspring.
Animals spread at random over the sites then give the constant case with $b=d=1$ (the Ricker model), and clustered animals the gamma case (the Hassell model)~\cite{brannstrom2005role}.
With $b=1$, the two broad forms are also known there, as the theta-Ricker and the Maynard Smith--Slatkin model~\cite{brannstrom2005role}.
We apply it to performance over system size.
Here, the load~$u$ takes the place of the cumulative hazard, and the surviving fraction is a useful output.
The model assumes that $F_Z$ does not change with~$N$.

\begin{table}[tbp]
  \centering\small%
  \caption{\textbf{Four distributions of susceptibility give four scalability laws} (Eq.~\ref{eq:laplace}, $u = (N/K)^{d}$).
  The gamma case has mean one and variance $q$.}
  \label{tab:susceptibility}
  \begin{tabular}{@{}lll@{}}
    \toprule
    susceptibility $Z$ & retained fraction $\mathcal{L}_Z(u)$ & law, after multiplication by $aN^{b}$ \\
    \midrule
    constant, $Z = 1$ & $e^{-u}$ & generalized interference ($c = -K^{-d}$) \\
    exponential, mean 1 & $(1+u)^{-1}$ & double power law ($c = d$) \\
    gamma, mean 1, variance $q$ & $(1+qu)^{-1/q}$ & between the two, for $0 < q \le 1$ \\
    uniform on $[0,1]$ & $(1-e^{-u})/u$ & generalized Lamb--Oseen \\
    \bottomrule
  \end{tabular}
\end{table}

Each distribution of~$Z$ gives one law (Table~\ref{tab:susceptibility}).
A constant susceptibility gives $P = aN^{b}e^{-(N/K)^{d}}$, the generalized interference law, which is the swarm interference law for $d = 1$.
An exponential susceptibility, with many tasks of low exposure and a few of high exposure, gives the double power law, whose tail scales as $N^{b-d}$ because the least exposed tasks keep contributing.
A~gamma susceptibility with mean one and variance $q$ gives a tail proportional to $N^{b-d/q}$ and interpolates between the constant and exponential cases for $0<q\leq1$.
The gamma case is not in the library, because it connects two laws that are: it approaches the constant case as $q \to 0$ and equals the exponential case at $q = 1$.
A uniform susceptibility, for example, the fraction of a task's duration spent in a contested region, gives the generalized Lamb--Oseen law. Its retained fraction is also known from chip production, for a uniform density of defects~\cite{murphy1964costsize}.

Heterogeneity changes which tasks carry the output as the load grows.
The mean susceptibility of the surviving output, $-\mathrm{d}\log\mathcal{L}_Z/\mathrm{d}u = \mathrm{E}[Ze^{-uZ}]/\mathrm{E}[e^{-uZ}]$, falls with the load.
For example, two routes with equal output and susceptibilities $0.5$ and $1.5$ each contribute half of the output without interference, but at $u = 2$ the less exposed route contributes $1/(1+e^{-2}) \approx 88\,\%$.
Because $e^{-uz}$ is convex in $z$, Jensen's inequality gives $\mathrm{E}[e^{-uZ}] \ge e^{-u\,\mathrm{E}[Z]}$, so replacing a variable susceptibility by its mean underestimates the retained output.
At $u = 2$ and mean susceptibility one, a constant, a uniform (on $[0,2]$), and an exponential susceptibility retain $13.5$, $24.5$ and $33.3\,\%$ of the output.
A fit cannot fix the scale of $Z$, since multiplying $Z$ by $\kappa > 0$ and $K$ by $\kappa^{1/d}$ leaves the curve unchanged.
A fitted $K$ therefore has a physical meaning only relative to a chosen reference exposure.

For a uniform susceptibility on $[0,1]$, the way the rates of the tasks combine gives two four-parameter forms.
If tasks run in parallel and their outputs add, the arithmetic mean of the retained rates gives the generalized Lamb--Oseen law
\begin{equation}
  P_{\mathrm{A}}(N) = aN^{b}\,\frac{1-e^{-u}}{u} = aK^{d}N^{b-d}\bigl(1-e^{-(N/K)^{d}}\bigr)\;.
  \label{eq:glo}
\end{equation}
It rises as $aN^{b}$ and falls as $aK^{d}N^{b-d}$.
Its logarithmic slope, $b - d + du/(e^{u}-1)$, falls strictly from $b$ to $b-d$, so the law has one maximum if and only if $0 < b < d$.
For $b = 1$ and $d = 2$ it is the Lamb--Oseen form of the library, and for $b = d$ the Weibull form.
If equal amounts of work are done one after another, the time per unit of work grows as $e^{zu}$, and the rate is the reciprocal of the mean time, the harmonic mean of the retained rates.
This gives the generalized Planck law
\begin{equation}
  P_{\mathrm{H}}(N) = aN^{b}\,\frac{u}{e^{u}-1}\;,
  \label{eq:gpl}
\end{equation}
which also rises as $aN^{b}$ but falls as $aK^{-d}N^{b+d}e^{-u}$.
Its logarithmic slope, $b + d - du/(1-e^{-u})$, falls from $b$ to $-\infty$, so it has one maximum for all $b, d > 0$; for $d = 1$ it is the Planck form of the library.
In the parallel case, the least exposed tasks carry the output at high load, whereas in the serial case, the slowest jobs take most of the time.

\paragraph{Proof that a finite optimum cannot be guaranteed (Sec.~\ref{sec:results:susceptibility}).}
The central idea is that an arbitrarily small contribution from tasks immune to interference can fundamentally change the large-scale behavior of a system while remaining undetectable over the measured range.
Consider any performance curve $P(N) = aN^{b}\mathcal{L}_Z(u)$ with $u = (N/K)^{d}$ and $a,b,d,K > 0$ that attains a finite global maximum.
Let $N_1$ be the largest measured size, $u_1 = (N_1/K)^d$, and $\varepsilon > 0$ an arbitrary relative tolerance.
Suppose that a fraction $\delta \in (0,1)$ of the output attainable without interference comes from tasks immune to interference.
The resulting performance is
\begin{equation}
  \tilde P(N) = \underbrace{(1-\delta)P(N)}_{\text{original contribution}} + \underbrace{\delta aN^{b}}_{\text{interference-free contribution}}.
  \label{eq:immune}
\end{equation}
This modified curve belongs to the same model, with susceptibility set to zero with probability $\delta$ and drawn from the original distribution otherwise.
The relative difference between the two curves is
\begin{equation}
  \frac{\tilde P(N)-P(N)}{P(N)} = \delta\left[\frac{1}{\mathcal{L}_Z(u)}-1\right]\;.
\end{equation}
Since $\mathcal{L}_Z(u)$ is nonincreasing in $u$, this difference is largest at $N_1$ within the measured range.
We can therefore choose $\delta$ sufficiently small that the relative difference remains below $\varepsilon$ throughout this range.
At the same time, $\tilde P(N) \geq \delta aN^{b}$, which grows without bound as $N\to\infty$.
Thus, even a measured peak followed by a pronounced decline is compatible with a system whose performance eventually exceeds any finite value. \hfill$\square$

\subsection{Two laws from activation and survival}\label{sec:methods:activation}

A second robot can help to complete a task or get in its way, and a single susceptibility describes only the second role.
We therefore give each site or task two nonnegative variables, its accessibility $X$ to a useful partner and its exposure $Y$ to disruptive encounters, with reference exposures $s(N)$ and $t(N)$ at size~$N$.
Suppose that, given $X$ and $Y$, useful and disruptive encounters are independent Poisson counts with means $Xs$ and $Yt$, and that a productive opportunity needs at least one useful and no disruptive encounter.
Then, for a capacity $C$,
\begin{equation}
  \frac{P(N)}{C} = \mathrm{E}\bigl[(1-e^{-Xs})\,e^{-Yt}\bigr] = \mathcal{L}(0,t) - \mathcal{L}(s,t), \qquad
  \mathcal{L}(s,t) = \mathrm{E}\bigl[e^{-sX-tY}\bigr].
  \label{eq:activation}
\end{equation}
The joint Laplace transform $\mathcal{L}$ allows accessibility and exposure to be correlated, for example, when the most accessible sites are also the most crowded.
A single performance curve follows one path through this two-dimensional transform and cannot recover the joint distribution.

For the function library we take the simplest case, $Y = 1$, $s = (N/K)^{b}$ and $t = (N/L)^{d}$, with $C$, $K$, $L$, $b$ and $d$ positive.
An exponential accessibility with mean one gives the Hill activation $\times$ survival law
\begin{equation}
  P(N) = C\,\frac{(N/K)^{b}}{1+(N/K)^{b}}\,e^{-(N/L)^{d}}\;,
  \label{eq:hillsurv}
\end{equation}
and a fixed accessibility $X = 1$ gives the Weibull activation $\times$ survival law
\begin{equation}
  P(N) = C\,\bigl(1-e^{-(N/K)^{b}}\bigr)\,e^{-(N/L)^{d}}\;.
  \label{eq:weibsurv}
\end{equation}
The logarithmic slope of Eq.~\eqref{eq:hillsurv} is $b/(1+s) - dt$.
Its first term is the gain from additional opportunities, and its second the loss from congestion, and the two cross at the only maximum.
The slope of Eq.~\eqref{eq:weibsurv}, $bs/(e^{s}-1) - dt$, also falls strictly, from $b$ to $-\infty$, so this law has one maximum as well.
Because the rise and the decline have separate scales $K$ and $L$, a curve can level off well before congestion sets in, and both laws can fit a broad shoulder and a steep decline on the same curve.
The two laws have five parameters, as many as the double power law with a constant and more than the other forms of the library, and reduce to the Hill and Weibull forms of the library only in the limit $L \to \infty$.

\subsection{Fitting}\label{sec:methods:fitting}

We fit each function by least squares on residuals scaled by the curve's range, and the AICc likelihood adds the assumption of Gaussian errors of constant variance~\cite{burnham2002model}.
The scaling leaves the least-squares solution unchanged and puts the residuals of all curves on one scale.
Each start is solved by two least-squares routines of SciPy~1.10~\cite{virtanen2020scipy}, \texttt{curve\_fit} and \texttt{least\_squares}.
\texttt{least\_squares} uses a trust-region reflective algorithm~\cite{branch1999subspace}.
\texttt{curve\_fit} uses the same algorithm for forms with parameter bounds and the Levenberg--Marquardt algorithm~\cite{more1978levenberg} for forms without.
The four functions that are linear in their parameters are instead solved exactly by linear least squares.
Note that fitting in log space would assume multiplicative errors instead, and we report it as a separate check below.

Every fit starts from its initial values and from random perturbations of them, falls back to differential evolution when these starts fail or fit poorly, and is polished until a further pass no longer lowers its AICc.
We perturb the starting values \LocRestarts{} times, multiplying positive parameters by a log-uniform factor and shifting the others.
Differential evolution~\cite{storn1997differential}, a global optimizer, runs when no restart converges or when the best \Rsq{} is below \LocDETrigger, and we keep its result only if it lowers the squared error.
The polish repeats a local solve from the current parameters and stops when a pass lowers the AICc by less than \LocPolishTol.
All random streams are seeded, so a fitting run can be reproduced.

An archive keeps the best fit ever found for each pair of curve and form, and stored parameters are replayed on the data to confirm their error.
We store parameters with \LocArchiveDigits{} significant digits and check that every stored fit reproduces its error to a relative tolerance of $10^{-7}$.
A~fit that fails this replay is polished again or removed.

The procedure above applies to the fits on full curves.
A~window fit starts from generic values with \LocRestartsWindow{} random restarts and uses neither differential evolution nor the archive, so the full-curve fits received more search effort than the window fits.

\subsection{Selection, coverage, and stability}
\label{sec:methods:selection}
We rank forms by AICc with the noise variance counted as a parameter, so a four-parameter form is charged for five and the correction stays finite on seven-point windows.
For $n$ points, a residual sum of squares $\text{SSE}$ and $K = k + 1$ parameters, $\text{AICc} = n \ln(\text{SSE}/n) + 2K + 2K(K+1)/(n-K-1)$~\cite{hurvich1989regression,burnham2002model}.
The last term is undefined for $n \le K + 1$, and a form with too many parameters for a window drops out of that window.
Every form with at most four parameters competes on a window of seven observations.
The three five-parameter forms require at least eight observations for their AICc to be defined.
At seven observations, the small-sample correction adds 60 AICc units for four model parameters, 20 for three, and 8 for two.
At eight observations, it adds 84 units for five model parameters and 30 for four.
Short windows, therefore, strongly favor simpler forms.
Counting only the $k$ model parameters changed the winning family on {\nw{\AiccConvFlips}} of \AiccConvTotal{} curves.

Families within two AICc units of the winner form its competitive set, a heuristic that carries no confidence level.
A difference below two units is commonly read as support for both forms~\cite{burnham2002model}.
In addition, we report a band of four units.
Membership marks families with comparable AICc support and makes no statement that one of them is correct.

A family is near-best on a curve when its \Rsq{} is within \CovGapTight{} of the best family's, and close when within \CovGapLoose, both thresholds of our choosing.
A family's \Rsq{} is the higher one of its functions.
We measure coverage by \Rsq{} because it asks only whether a function can follow a curve, independent of its number of parameters. Since this can favor functions with more parameters, we also count the curves on which a function's AICc is within four units of the lowest.
A~cover is a smallest set of families with a near-best member on every curve, which we find by exhaustive search.

We test each winner's stability by refitting under y-jitter, a wild bootstrap~\cite{wu1986jackknife} and leave-one-out~\cite{stone1974cross}, and separately by fitting in log space.
The jitter adds uniform noise of up to \JitLevelPct\,\% of the y-range to the performance values, which has the root-mean-square size of our per-trace extraction error, and refits all functions \JitRuns{} times.
The wild bootstrap flips the signs of the winner's residuals at random and refits the \nw{\LocBootTop} best families \LocBootReps{} times.
Leave-one-out compares the family of the AICc winner with the family of the function with the lowest leave-one-out prediction error.
The log-space check refits the best functions on the logarithm of the performance, which is possible only for the \LogspaceTotal{} curves with positive values.

We test whether datasets from one domain share winners more often than chance by permuting the winners over the datasets with hand-assigned domain groups.
The statistic is the share of same-group pairs of datasets that have the same winning family.
The groups are finer than the ten fields named in Sec.~\ref{sec:intro}.
For example, they split the robot-swarm curves by task.
Five groups hold a single curve and contribute no pair, so the statistic uses 54~same-group pairs from eight groups.

\subsection{Windows}\label{sec:methods:windows}

We use three window designs.
Each window contains the points up to a specified size.
It must contain at least \nw{\LocMinTrain} points, leave at least \nw{\LocMinTest} points for scoring, and differ from the other windows of the same curve.
This minimum training size keeps AICc defined for every function with at most four parameters, although it does not guarantee convergence or reliable parameter estimates.
The three five-parameter forms require at least eight observations (Sec.~\ref{sec:methods:selection}).

The fixed-fraction cuts end at \LocCutsPct\,\% of a curve's measured size range, counted from its smallest size.
They do not know where the performance peaks.
This design gives \IWCells{} windows on \IWDatasets{} curves for tail-error analysis and \RegCells{} windows on \RegDatasets{} curves for regret analysis.

We set the peak-relative cutoffs at \LocPeakFactors{} times the size of the observed optimum. Each window includes all measurements up to and including its cutoff.
We classify each window by its largest included size: before the optimum if this size is smaller than the optimum's size, at the optimum if they are equal, and past it otherwise.
This design gives \RegPCells{} windows on \RegPDatasets{} curves: \RegPreLadderCells{} before the optimum, \RegAtPeakCells{} at it, and \RegPostPeakCells{} past it.

The three-window design of Fig.~\ref{fig:windows} ends the first window at the last measured size below the optimum, the second after \WinTailA{} of the post-optimum points, and the third after half of those points.
These fractions refer to point counts, not distances along the size axis.
We report paired statistics only for the {\WinPairedN{}} curves that support all three windows.

The library contains \LocNestedPairs{} pairs of nested functions, in which the more general function includes the simpler one as a special case.
After the initial fits, we refit each more general function using the simpler function's fitted parameters, mapped to the general parameterization, as an additional starting point.
We retain whichever fit has the lower residual sum of squares.
This step uses only data from the same window.

\subsection{Prediction errors, regret, and baselines}
\label{sec:methods:decisions}

Tail error is the root-mean-square error on the held-out points divided by the full curve's performance range.
We rank families by this error on each window, representing each family by its member with the lowest AICc on that window.
On \nw{\IWRawFail} of the \IWCells{} windows, the AICc winner produced a non-finite forecast at one or more held-out sizes.
In these cases, we instead selected the form with the lowest in-window AICc among those with finite forecasts at all held-out sizes.

To obtain the recommended size, we first locate the maximum of the fitted curve over the full measured size range.
We search a grid of \LocGrid{} sizes and refine the maximum numerically.
The grid is logarithmic when the largest measured size exceeds ten times the smallest.
If the maximizing size exceeds the search limit, we replace it with that limit.
We set the search limit to \LocCapFactors{} times the window's largest size, without exceeding the largest size on the full curve.
We also use the largest size on the full curve as the widest search limit.
 This procedure clips the maximizer over the full range and does not recompute the maximum below each limit.
The two can differ only for a fit with several peaks, and no selected fit on the fixed-fraction and peak-relative windows has more than one.

For the exploratory check of Section~\ref{sec:results:limits}, we removed the forms that have no interior maximum for any admissible parameters: the linear, power-law, log-linear, Amdahl, Michaelis--Menten, saturating exponential, Hill, logistic, Gompertz, Weibull, Richards, and double Gompertz forms.
We then selected the lowest AICc among the remaining \fpeval{\LibForms-\PkcNeverPeakN} forms and scored it in the same way.
A~remaining form can peak but need not, so \nw{\PkcWinRising} of the \RobWinBeforeN{} restricted fits in the three-window design were still rising at the end of the full curve.

Regret is $1-P(\hat{x})/P(x^\ast)$, where $\hat{x}$ is the recommended size, $x^\ast$ is the observed curve optimum, and $P$ linearly interpolates the measured performance after averaging repeated measurements at each size.
This definition requires a performance measure with a meaningful zero and a positive maximum.

As a baseline, we evaluate the window best, the size with the highest measured performance within the window, using the same regret score.
Once the window contains the observed curve optimum, this baseline has zero regret by construction.
We therefore compare it with the fit only on windows ending before the optimum.

To compare overshooting and undershooting, we evaluate performance at the optimum's size multiplied and divided by the same factor, either $\sqrt{2}$ or $2$.
We include a factor only when both sizes lie within the full measured range and average the available comparisons within each curve.
This analysis uses linearly interpolated measurements without fitting a model and covers the \ShapeN{} retrograde curves included in the regret analysis of the fixed-fraction cuts.

\subsection{Traffic simulations as independent evaluation}
\label{sec:trafficsim}

We simulated three traffic models, with \LocAutoReps{} runs at each size to estimate mean performance and its uncertainty:
the Nagel--Schreckenberg model~\cite{nagel1992cellular}, its slow-to-start variant with velocity-dependent randomization~\cite{barlovic1998metastable}, and the continuous-velocity model of Krauss~\cite{krauss1998microscopic}.
The scaled quantity is the number of cars on a ring, and performance is measured by traffic flow.
We sampled \LocAutoSizes{} sizes up to \LocAutoNmax{} cars, half the ring's capacity.
For the Nagel--Schreckenberg model, we also ran an extended sweep up to the full capacity of \LocNaschFullNmax{} cars.
These simulation datasets are separate from the \NBench{} benchmark datasets.

We evaluated recommendations on runs independent of those used for fitting.
At each size, we split the runs by index into two halves.
We fitted the function library to fixed-fraction and peak-relative windows of the first half's mean curve, applying the same window requirements as for the benchmark corpus.
Peak-relative cuts and window classifications used the optimum of this training curve.
We then scored the fit's recommendation, the window best, and the other baselines on the second half's mean curve, relative to that curve's optimum.

We assessed whether each function describes the simulator's mean response within the uncertainty of the replicate means.
For each weighted fit, we divided the squared residual at each size by the squared standard error of the mean over the \LocAutoReps{} runs.
Reduced chi-squared is the sum of these weighted squared residuals divided by the residual degrees of freedom.
Values near one are consistent with discrepancies at the level of sampling uncertainty, assuming independent, approximately Gaussian errors and an adequate model.
Large values indicate discrepancies beyond that uncertainty.
Values near one do not establish that the function is the exact mean response.
Supplementary Table~\ref{tab:automata} gives the function with the lowest chi-squared for each automaton.

\subsection{Statistical analysis and reproducibility}
\label{sec:methods:statistics}

Full-curve results (coverage, winning families, and competitive sets) are descriptive counts over the \NBench{} curves.
Stability results are also descriptive: we call a winner stable when its family is selected again in at least \LocStablePct\,\% of the \JitRuns{} jitter refits or the \LocBootReps{} wild-bootstrap refits.
Window analyses include only curves meeting the requirements of each design.  Sample sizes are given in Sec.~\ref{sec:corpus}.
For the traffic simulations, each size has \LocAutoReps{} runs, and the weighted fits use the standard error of the mean.

Windows from the same dataset share data, so we use datasets as the units for statistical comparisons.
When a design contributes several windows per dataset, we first summarize each score by its median within that dataset.
Window-level counts, such as those for tail forecasts, are descriptive and are not accompanied by hypothesis tests.

We report 95\,\% percentile bootstrap intervals from \LocBoot{} resamples of the dataset.
Exact two-sided sign tests compare paired scores, such as the regret of the fit and of the window best, excluding ties.
These tests use only the signs of the differences and require no normality assumption.
Permutation tests for shared winning families are one-sided, testing for more shared winners than expected under permutation.
We report unadjusted p-values without applying a fixed significance threshold.
The comparison of search limits, the grouping of fits by peak location, and the selection among forms that can peak were chosen after inspecting the initial window results.
These analyses and their p-values are therefore exploratory.

\section*{Data availability}

Release v1.1.2 of the benchmark, with the data, the stored results, and the code of this paper, is publicly available at \url{https://github.com/heiko-hamann/retrograde-scalability-benchmark} and archived at Zenodo (\url{https://doi.org/10.5281/zenodo.25923552}).
The release holds one file per curve with its source, the raw runs of the traffic automata, the stored parameters of every fit, and the result files behind every figure, table, and number of this paper.
We withhold the values and the fitted parameters of one curve, the LMAPF curve, until its authors permit us to publish them; its fit statistics are included.

\section*{Code availability}

The same release holds the code: the function library, the fitting pipeline, the traffic automata, and the scripts for the windows, scores, and figures.
Its script \texttt{reproduce.py} rebuilds the numbers, tables, and figures of this paper from the stored results, except for the LMAPF panel of Fig.~\ref{fig:gallery}, and checks the generated numbers against their published values.

\subsection*{Use of AI tools}
  Agentic AI was used throughout this project.
  Claude models wrote the code, including the fitting pipeline, the function library, and the simulators, ran the analyses, and produced the figures and tables.
  They also checked references against their sources and reviewed the manuscript.
  The models involved were Claude Opus 4.6 to 5.6, Claude Fable 5.0 to 5.2, and OpenAI ChatGPT 5.5 to GPT-6.3 Astra.
  The author conceived and directed the research, posed the questions, hypotheses, and framing, made every methodological and curatorial decision, including the
  composition of the corpus, the selection criterion, and the design of the window analyses, audited the generated code, results, and text, and takes full
  responsibility for the correctness and interpretation of everything reported.
  None of these tools meets authorship criteria.

\section*{Competing interests}
The author declares no competing interests.

\section*{Acknowledgements}
The author thanks He Jiang (CMU) for providing the raw data of a plot from~\cite{jiang2026lmapf}.

 \section*{Funding}
This work was partially funded by the Deutsche Forschungsgemeinschaft (DFG, German Research Foundation) under Germany's Excellence Strategy, EXC 2117, project number 422037984.

\newpage
\appendix

  \setcounter{table}{0}
  \setcounter{figure}{0}
  \renewcommand{\thetable}{S\arabic{table}}
  \renewcommand{\thefigure}{S\arabic{figure}}
  \renewcommand{\theHtable}{S\arabic{table}}
  \renewcommand{\theHfigure}{S\arabic{figure}}
  \renewcommand{\tablename}{Supplementary Table}

\section{Dataset table}
{\footnotesize
\setlength{\LTcapwidth}{\textwidth}
\setlength{\tabcolsep}{2.5pt}
\newcommand{\masterhead}{\textbf{no.} & \textbf{system} & \textbf{origin} & \textbf{\textit{n}} & \textbf{sh} & \textbf{tr} & \textbf{AICc winner} & \textbf{\textit{R}\textsuperscript{2}} & \textbf{CS} & \textbf{jit} & \textbf{frag} & \textbf{boot} & \textbf{LOO} & \textbf{rank} & \textbf{reg} & \textbf{src} \\}
\rowcolors{6}{black!7}{}
\begin{longtable}{c L{2.6cm} l c c L{1.1cm} L{2.0cm} c c c c c c c c c}
\caption{The \NBench{} curves of the corpus, the form selected on each full curve and the stability of this selection.
\textbf{origin}: how the source obtained the data, as an experiment (exp.: measurements on a physical system in the laboratory, in the field or on computer hardware), a simulation (sim.: output of a computer simulation of the system) or a model (a curve computed from equations).
\textbf{\textit{n}}: number of points.
\textbf{sh}: shape of the curve (R retrograde, m mild decline, S saturating; R* retrograde only in a derived performance measure; Methods).
\textbf{tr}: transformation applied to the performance values before fitting (-- none).
\textbf{AICc winner}, \textbf{\textit{R}\textsuperscript{2}}: the form with the lowest AICc on the full curve and the \Rsq{} of its fit.
\textbf{CS}: number of families in the competitive set, including the winner.
\textbf{jit}: stability under jitter of $\pm\JitLevelPct$\,\% of the y-range, given by the share of the \JitRuns{} refits that select the winner's family again (stable: at least \LocStablePct\,\%; mod.: at least 50\,\%; sens.: less than 50\,\%; unres.: unresolved, because the refit failed even without jitter).
\textbf{frag}: smallest tested jitter level (1, 2, 3.5 or 5\,\%) at which this share falls below \LocStablePct\,\% (-- none, or the curve was not digitized).
\textbf{boot}: share of the \LocBootReps{} wild-bootstrap refits that select the winner's family again.
\textbf{LOO}: whether the family with the lowest leave-one-out error is the AICc winner (\cmark{} yes, \xmark{} no).
\textbf{rank}: rank of the window's AICc winner by tail error among the {\IWNRanked{}} families, as the median over the curve's fixed-fraction windows (1 is the lowest tail error; -- no window).
\textbf{reg}: median regret of the selected fit over the same windows, with the search limit at the end of the full curve.
\textbf{src}: source of the curve; for curve~32, source of the task, whose data we generated in ARGoS.}
\label{tab:master}\\
\toprule
\masterhead
\midrule
\endfirsthead
\rowcolor{white}\caption[]{(continued)}\\
\toprule
\rowcolor{white}\masterhead
\midrule
\endhead
\endfoot
\bottomrule
\endlastfoot
1 & Urban road network traffic & sim. & 77 & R & -- & Extended Kohlrausch & 0.942 & 2 & stable & 3.5\% & 0.72 & \xmark & 1 & 0.02 & \cite{src01} \\
2 & Highway traffic & exp. & 275 & R & -- & Broken power law & 0.422 & 1 & stable & -- & 0.90 & \xmark & 6 & 0.21 & \cite{src02} \\
3 & Robot foraging (completion time) & sim. & 10 & R & $1200-t$ & Lognormal Peak & 0.895 & 2 & stable & -- & 0.47 & \cmark & 6.5 & 0.04 & \cite{src04} \\
4 & Task allocation in a robot swarm & sim. & 27 & S & -- & Sqrt-Affine & 1.000 & 1 & stable & 3.5\% & 0.76 & \xmark & 10 & 0.03 & \cite{src05} \\
5 & Robot swarm, Steiner trees & sim. & 24 & R & -- & Hill activation $\times$ survival & 0.979 & 1 & stable & -- & 0.66 & \cmark & 5 & 0.01 & \cite{src06} \\
6 & Bucket brigading in robot foraging & sim. & 8 & R & -- & Kohlrausch & 0.954 & 4 & mod. & 1.0\% & 0.81 & \xmark & -- & -- & \cite{src07} \\
7 & Robot foraging with interference & model & 39 & R & -- & Hill activation $\times$ survival & 1.000 & 1 & mod. & 2.0\% & 0.63 & \xmark & 4 & 0.00 & \cite{lerman2002mathematical} \\
8 & Robot team coordination & sim. & 29 & R & -- & Generalized Lamb-Oseen & 0.991 & 1 & stable & 5.0\% & 0.47 & \cmark & 16 & 0.00 & \cite{src09} \\
9 & Networked swarm, sensor range & sim. & 44 & m & -- & Constant + double power & 0.997 & 1 & stable & -- & 1.00 & \cmark & 2 & 0.00 & \cite{src10} \\
10 & Swarm taxis success rate & sim. & 51 & R & -- & Weibull activation $\times$ survival & 0.995 & 1 & stable & -- & 0.94 & \cmark & 2 & 0.00 & \cite{hamann2013towards} \\
11 & HNO$_3$ electrolyte conductivity & exp. & 38 & R & -- & Weibull activation $\times$ survival & 0.998 & 1 & stable & -- & 0.81 & \cmark & 6 & 0.00 & \cite{src13} \\
12 & Consensus speed in a networked swarm & sim. & 20 & R & -- & Hill activation $\times$ survival & 0.999 & 3 & sens. & 1.0\% & 0.37 & \xmark & 6 & 0.00 & \cite{src14} \\
13 & Coverage by a robot swarm & sim. & 20 & R* & $y^2\!/x$ & Constant + double power & 0.987 & 1 & stable & -- & 0.89 & \xmark & 4 & 0.00 & \cite{src15} \\
14 & Swarm tracking of evasive targets & sim. & 44 & R & -- & Double Power & 0.997 & 1 & stable & 3.5\% & 0.76 & \cmark & 7 & 0.00 & \cite{src16} \\
15 & Collective chase and escape & sim. & 14 & m & -- & Constant + double power & 1.000 & 1 & stable & -- & 1.00 & \cmark & -- & -- & \cite{src17} \\
16 & Competitive multi-swarm puck collection & sim. & 10 & R & -- & Gamma Peak & 0.992 & 3 & mod. & 3.5\% & 0.98 & \xmark & 9.5 & 0.00 & \cite{src18} \\
17 & LiPF$_6$ electrolyte conductivity & exp. & 11 & R & -- & Weibull activation $\times$ survival & 1.000 & 1 & sens. & 1.0\% & 0.66 & \cmark & 11 & 0.00 & \cite{src19} \\
18 & Distributed odor source localization & sim. & 10 & R & -- & Gamma Peak & 0.975 & 2 & stable & -- & 0.56 & \cmark & 7 & 0.01 & \cite{src20} \\
19 & MySQL database throughput & exp. & 18 & R & -- & Weibull activation $\times$ survival & 0.997 & 1 & stable & -- & 0.94 & \cmark & 5.5 & 0.00 & \cite{src22} \\
20 & Object manipulation by a robot swarm & sim. & 16 & R & -- & Planck-form & 0.981 & 3 & mod. & 2.0\% & 0.67 & \cmark & 7 & 0.01 & \cite{src23} \\
21 & Juvenile coho salmon foraging success & exp. & 88 & R & -- & Broken power law & 0.469 & 3 & stable & -- & 0.69 & \xmark & 12 & 0.14 & \cite{src24} \\
22 & Multi-robot warehouse throughput & sim. & 78 & R & -- & Hill activation $\times$ survival & 0.979 & 3 & sens. & 1.0\% & 0.04 & \cmark & 1 & 0.00 & \cite{src25} \\
23 & N-bead swimmer locomotion & sim. & 26 & R & -- & Hill activation $\times$ survival & 0.979 & 1 & stable & -- & 0.80 & \xmark & 24 & 0.02 & \cite{src26} \\
24 & Robot throughput at a common target area & model & 35 & R & -- & Constant + double power & 0.988 & 1 & stable & -- & 1.00 & \cmark & 7 & 0.00 & \cite{src27} \\
25 & Collective decision accuracy under competition & model & 27 & m & -- & Constant + double power & 0.997 & 1 & stable & -- & 1.00 & \cmark & 2 & 0.00 & \cite{src28} \\
26 & Ising dynamics on random graphs & sim. & 41 & R & -- & Constant + double power & 0.999 & 1 & stable & -- & 1.00 & \cmark & 2 & -- & \cite{src29} \\
27 & Sailfish group hunting (model) & sim. & 59 & R & -- & Broken power law & 1.000 & 1 & stable & -- & 1.00 & \cmark & 1 & 0.01 & \cite{src30} \\
28 & Robot foraging with pheromone trails & sim. & 13 & m & -- & Weibull activation $\times$ survival & 1.000 & 1 & sens. & 1.0\% & 1.00 & \cmark & 3 & 0.00 & \cite{src31} \\
29 & PDE solver scalability & exp. & 12 & S & -- & Double Power & 1.000 & 1 & mod. & 2.0\% & 0.99 & \xmark & -- & -- & \cite{src32} \\
30 & Li-ion electrolyte conductivity & model & 25 & R & -- & Generalized Interference & 1.000 & 1 & mod. & 1.0\% & 0.83 & \cmark & 4 & 0.00 & \begin{tabular}[t]{@{}r@{}}\cite{src33}\\\cite{src33b}\end{tabular} \\
31 & Lifelong multi-agent path finding (Paris map) & sim. & 10 & S & -- & Broken power law & 0.994 & 4 & sens. & 1.0\% & 0.60 & \xmark & 7 & 0.00 & \cite{jiang2026lmapf} \\
32 & Stick pulling by robots (ARGoS) & sim. & 31 & R & -- & Hill activation $\times$ survival & 0.997 & 1 & stable & -- & 1.00 & \cmark & 17 & 0.03 & \cite{ijspeert2001collaboration} \\
\end{longtable}
}
{\small
\setlength{\LTcapwidth}{\textwidth}
\newcommand{\axeshead}{\textbf{no.} & \textbf{\textit{x}} & \textbf{\textit{y}} & \textbf{transformation} \\}
\rowcolors{6}{black!7}{}
\begin{longtable}{r l l l}
\caption{Axes of the \NBench{} curves.
\textbf{no.}: number of the curve, as in Supplementary Table~\ref{tab:master}.
\textbf{\textit{x}}: the scaled quantity.
\textbf{\textit{y}}: the performance measure.
\textbf{transformation}: transformation applied to the performance values before fitting (-- none).}
\label{tab:axes}\\
\toprule
\axeshead
\midrule
\endfirsthead
\rowcolor{white}\caption[]{(continued)}\\
\toprule
\rowcolor{white}\axeshead
\midrule
\endhead
\endfoot
\bottomrule
\endlastfoot
1 & network vehicle density $K_w$ (veh/km) & network flow $q_w$ (veh/h) & -- \\
2 & vehicle density (veh/km) & flux q (veh/h) & -- \\
3 & number of robots & 1200 $-$ completion time (s) & $1200-t$ \\
4 & number of robots & objects collected in 60 min & -- \\
5 & robot density $\rho$ (robots/mm$^2$) & success probability P & -- \\
6 & number of robots & items collected & -- \\
7 & number of robots & group efficiency (1/time to 80 \% of pucks) & -- \\
8 & number of robots & pucks retrieved in 9 min & -- \\
9 & sensor range r & mean best NK fitness & -- \\
10 & group size N & success rate & -- \\
11 & HNO$_3$ concentration (wt\%) & conductivity (S/cm) & -- \\
12 & network outdegree k & polarization speed c & -- \\
13 & group size N & $y^2/x$ (coverage metric) & $y^2\!/x$ \\
14 & number of neighbors k & tracking performance & -- \\
15 & initial number of targets & escape time per target $\tau$ & -- \\
16 & number of robots & pucks collected & -- \\
17 & salt fraction y & conductivity (mS/cm) & -- \\
18 & group size N & performance P & -- \\
19 & client threads & throughput (tps) & -- \\
20 & number of Kilobots & reward/step & -- \\
21 & group size N & foraging success (events/min) & -- \\
22 & number of agents & throughput (tasks/timestep) & -- \\
23 & number of beads N & $\bar v/v_0$ (norm. velocity) & -- \\
24 & number of lanes K & asymptotic throughput (1/s) & -- \\
25 & competition strength $\beta$ & collective accuracy & -- \\
26 & mean degree k & mean time $\langle T \rangle$ to final state & -- \\
27 & predator group size N & relative capture rate per predator & -- \\
28 & swarm size S & collection per robot & -- \\
29 & grid points per compute node & work rate (DOF·CG iterations / node / s) & -- \\
30 & Li concentration (mol/dm$^3$) & electrolyte conductivity (mS/cm) & -- \\
31 & number of agents & throughput (goals/timestep) & -- \\
32 & number of robots & collaboration rate [1/min] & -- \\
\end{longtable}
}

\section{The function library: formulas, classes, origins}
{\small
\setlength{\LTcapwidth}{\textwidth}
\setlength{\tabcolsep}{4pt}
\renewcommand{\hyperref}[2][]{#2}
\newcommand{\formulahead}{\textbf{function} & \textbf{\textit{f}(\textit{x})} & \textbf{\textit{k}} & \textbf{class} & \textbf{origin} \\}
\begin{longtable}{L{4.4cm} L{4.6cm} c c L{4.3cm}}
\caption{The {\LibForms{}} forms of the library, grouped by their nominal large-$N$ class.
\textbf{function}: name of the form, as in Supplementary Table~\ref{tab:master}.
\textbf{\textit{f}(\textit{x})}: formula, with $x$ the scaled quantity.
\textbf{\textit{k}}: number of parameters.
\textbf{class}: nominal class, that is, the behavior of the form as the size grows without bound under the usual parameter signs (A persistent growth, B nonzero ceiling, C algebraic decline, D exponential-family decline, E lognormal decline, F local polynomial).
\textbf{origin}: source of the form (--- generic form without a single source).
The squares show the colors of Fig.~\ref{fig:gallery}: each class has one hue, and each form its own shade of it.
For {\ClassByFit{}} of the {\LibForms{}} forms, the class of a fit depends on the fitted parameters and can differ from the nominal class.
A~class is not a family: two pairs of forms are the same model under a change of parameters and count as one family each (Amdahl and Michaelis-Menten; Interference and Gamma Peak), so the {\LibForms{}} forms give {\LibFamilies{}} families.
A brace joins the two forms of such a family.}
\label{tab:formulas}\\
\toprule
\formulahead
\midrule
\endfirsthead
\caption[]{(continued)}\\
\toprule
\formulahead
\midrule
\endhead
\endfoot
\bottomrule
\endlastfoot
\makebox[0pt][l]{\textcolor[HTML]{E34948}{\rule[-0.05em]{0.7em}{0.7em}}~\textbf{A --- persistent growth}} & & & & \\*[1pt]
\textcolor[HTML]{EB807F}{\rule[-0.05em]{0.7em}{0.7em}}~\hyperref[fn:linear]{Linear} & $\lambda x$ & 1 & A & --- \\
\textcolor[HTML]{B13938}{\rule[-0.05em]{0.7em}{0.7em}}~\hyperref[fn:power_law]{Power Law} & $a x^{b}$ & 2 & A & --- \\
\textcolor[HTML]{F09B9A}{\rule[-0.05em]{0.7em}{0.7em}}~\hyperref[fn:log_linear]{Log-Linear} & $a \ln x + b$ & 2 & A & --- \\
\textcolor[HTML]{8D2D2D}{\rule[-0.05em]{0.7em}{0.7em}}~\hyperref[fn:g]{Mixed Powers} & $a\sqrt{x} + b x + c$ & 3 & A & --- \\
\textcolor[HTML]{E34948}{\rule[-0.05em]{0.7em}{0.7em}}~\hyperref[fn:sqrt_affine]{Sqrt-Affine} & $(a + \sqrt{b + c x})(d + x)$ & 4 & A & this project, search with PySR \cite{cranmer2023pysr} \\
\addlinespace[2pt]
\makebox[0pt][l]{\textcolor[HTML]{EDA100}{\rule[-0.05em]{0.7em}{0.7em}}~\textbf{B --- nonzero ceiling}} & & & & \\*[1pt]
\textcolor[HTML]{F2BD4C}{\rule[-0.05em]{0.7em}{0.7em}}~\hyperref[fn:amdahl]{Amdahl} & $\sigma x / (1 + \alpha(x-1))$ & 2 & B & \cite{amdahl1967validity} \\*
\makebox[0pt][l]{\hspace*{9.6em}\smash{\raisebox{0.545\baselineskip}{$\left.\vcenter{\hbox{\rule{0pt}{1.85\baselineskip}}}\right\}$}}}\textcolor[HTML]{F0AF26}{\rule[-0.05em]{0.7em}{0.7em}}~\hyperref[fn:mm]{Michaelis-Menten} & $a x / (b + x)$ & 2 & B & \cite{michaelis1913kinetik} \\
\textcolor[HTML]{9A6900}{\rule[-0.05em]{0.7em}{0.7em}}~\hyperref[fn:neg_exp]{Exponential Saturation} & $a(1 - e^{-b x})$ & 2 & B & --- \\
\textcolor[HTML]{F5CB73}{\rule[-0.05em]{0.7em}{0.7em}}~\hyperref[fn:hill]{Hill} & $a x^{n} / (b^{n} + x^{n})$ & 3 & B & \cite{hill1910possible} \\
\textcolor[HTML]{B97E00}{\rule[-0.05em]{0.7em}{0.7em}}~\hyperref[fn:logistic]{Logistic} & $L / (1 + e^{-k(x-x_0)})$ & 3 & B & \cite{verhulst1838notice} \\
\textcolor[HTML]{D59100}{\rule[-0.05em]{0.7em}{0.7em}}~\hyperref[fn:gompertz]{Gompertz} & $a\, e^{-b e^{-c x}}$ & 3 & B & \cite{gompertz1825nature} \\
\textcolor[HTML]{EEA70F}{\rule[-0.05em]{0.7em}{0.7em}}~\hyperref[fn:weibull]{Weibull} & $a(1 - e^{-(x/b)^{c}})$ & 3 & B & \cite{weibull1951statistical} \\
\textcolor[HTML]{EDA100}{\rule[-0.05em]{0.7em}{0.7em}}~\hyperref[fn:richards]{Richards} & $L / (1 + e^{-k(x-x_0)})^{\nu}$ & 4 & B & \cite{richards1959flexible} \\
\textcolor[HTML]{765000}{\rule[-0.05em]{0.7em}{0.7em}}~\hyperref[fn:floor_double_power]{Constant + double power} & $y_0 + a x^{b} / (1 + (x/K)^{c})$ & 5 & B & this project, search with EqFind \cite{eqfind2026}; extends the double power law \\
\addlinespace[2pt]
\makebox[0pt][l]{\textcolor[HTML]{4A3AA7}{\rule[-0.05em]{0.7em}{0.7em}}~\textbf{C --- algebraic decline}} & & & & \\*[1pt]
\textcolor[HTML]{342975}{\rule[-0.05em]{0.7em}{0.7em}}~\hyperref[fn:hamel]{Lamb-Oseen} & $(1 - e^{-a x^{2}})/(b x)$ & 2 & C & Hamel--Oseen vortex \cite{hamel1917spiral,oseen1912wirbel} \\
\textcolor[HTML]{6B5DB7}{\rule[-0.05em]{0.7em}{0.7em}}~\hyperref[fn:hayes]{Hayes} & $x / (a + b x^{2})$ & 2 & C & \cite{hayes2002how} \\
\textcolor[HTML]{897FC6}{\rule[-0.05em]{0.7em}{0.7em}}~\hyperref[fn:gunther]{Gunther (USL)} & $c_1 x / (1 + a_1(x-1) + b_1 x(x-1))$ & 3 & C & \cite{gunther2007guerrilla} \\
\textcolor[HTML]{4A3AA7}{\rule[-0.05em]{0.7em}{0.7em}}~\hyperref[fn:double_power]{Double Power} & $a x^{b} / (1 + (x/K)^{c})$ & 4 & C & \cite{hopkins2007observational,caballero2023broken} \\
\textcolor[HTML]{251D54}{\rule[-0.05em]{0.7em}{0.7em}}~\hyperref[fn:gen_lamb_oseen]{Generalized Lamb-Oseen} & $a x^{b} (1 - e^{-(x/K)^{d}}) / (x/K)^{d}$ & 4 & C & this project: arithmetic mean over a uniform frailty \cite{vaupel1979impact,balan2020tutorial}; generalizes Lamb--Oseen \\
\textcolor[HTML]{AEA6D7}{\rule[-0.05em]{0.7em}{0.7em}}~\hyperref[fn:broken_power]{Broken power law} & $A (x/x_0)^{p} \;(x<x_0),\; A (x/x_0)^{-q} \;(x\ge x_0)$ & 4 & C & broken power law; suggested by a search with EqFind \cite{eqfind2026} \\
\addlinespace[2pt]
\makebox[0pt][l]{\textcolor[HTML]{2A78D6}{\rule[-0.05em]{0.7em}{0.7em}}~\textbf{D --- exponential-family decline}} & & & & \\*[1pt]
\textcolor[HTML]{2467B8}{\rule[-0.05em]{0.7em}{0.7em}}~\hyperref[fn:f]{Gamma Decay} & $a x e^{-b x}$ & 2 & D & --- \\
\textcolor[HTML]{4C8EDD}{\rule[-0.05em]{0.7em}{0.7em}}~\hyperref[fn:hamann]{Interference}\newline\hspace*{1em}(= Gamma Peak) & $a x^{b} e^{c x}$ & 3 & D & \cite{hamann2013towards,hamann2026swarm} \\*
\makebox[0pt][l]{\hspace*{9.6em}\smash{\raisebox{1.045\baselineskip}{$\left.\vcenter{\hbox{\rule{0pt}{2.85\baselineskip}}}\right\}$}}}\textcolor[HTML]{4C8EDD}{\rule[-0.05em]{0.7em}{0.7em}}~\hyperref[fn:gamma_peak]{Gamma Peak} & $a x^{b} e^{-c x}$ & 3 & D & (= Interference, $c\to-c$) \\
\textcolor[HTML]{6EA3E3}{\rule[-0.05em]{0.7em}{0.7em}}~\hyperref[fn:gumbel]{Gumbel} & $(c/\beta) e^{-(x-\mu)/\beta} e^{-e^{-(x-\mu)/\beta}}$ & 3 & D & \cite{gumbel1958statistics} \\
\textcolor[HTML]{1E569A}{\rule[-0.05em]{0.7em}{0.7em}}~\hyperref[fn:planck]{Planck-form} & $a x^{b} / (e^{c x} - 1)$ & 3 & D & Planck-form \cite{planck1901gesetz} \\
\textcolor[HTML]{2A78D6}{\rule[-0.05em]{0.7em}{0.7em}}~\hyperref[fn:gen_hamann]{Generalized Interference} & $a x^{b} e^{c x^{d}}$ & 4 & D & this project, generalizing \cite{hamann2013towards}; generalized gamma form \cite{stacy1962generalization} \\
\textcolor[HTML]{8AB5E8}{\rule[-0.05em]{0.7em}{0.7em}}~\hyperref[fn:double_gompertz]{Double Gompertz} & $a\, e^{b\, e^{e^{c x}}}$ & 3 & D & this project, search with PySR \cite{cranmer2023pysr} \\
\textcolor[HTML]{174276}{\rule[-0.05em]{0.7em}{0.7em}}~\hyperref[fn:gen_planck]{Generalized Planck} & $a x^{b} (x/K)^{d} / (e^{(x/K)^{d}} - 1)$ & 4 & D & this project: harmonic mean over a uniform frailty; generalizes Planck-form \\
\textcolor[HTML]{113056}{\rule[-0.05em]{0.7em}{0.7em}}~\hyperref[fn:hill_survival]{Hill activation $\times$ survival} & $C (x/K)^{b} e^{-(x/L)^{d}} / (1 + (x/K)^{b})$ & 5 & D & this project, activation $\times$ survival; Hill activation \cite{hill1910possible} \\
\textcolor[HTML]{AAC9EF}{\rule[-0.05em]{0.7em}{0.7em}}~\hyperref[fn:weibull_survival]{Weibull activation $\times$ survival} & $C (1 - e^{-(x/K)^{b}}) e^{-(x/L)^{d}}$ & 5 & D & this project, activation $\times$ survival; Weibull activation \cite{weibull1951statistical} \\
\addlinespace[2pt]
\makebox[0pt][l]{\textcolor[HTML]{1BAF7A}{\rule[-0.05em]{0.7em}{0.7em}}~\textbf{E --- lognormal decline}} & & & & \\*[1pt]
\textcolor[HTML]{1BAF7A}{\rule[-0.05em]{0.7em}{0.7em}}~\hyperref[fn:lognormal_peak]{Lognormal Peak} & $a\exp\!\big(-\tfrac{(\ln x-\mu)^{2}}{2\sigma^{2}}\big)$ & 3 & E & --- \\
\addlinespace[2pt]
\makebox[0pt][l]{\textcolor[HTML]{EB6834}{\rule[-0.05em]{0.7em}{0.7em}}~\textbf{F --- local polynomial}} & & & & \\*[1pt]
\textcolor[HTML]{F19571}{\rule[-0.05em]{0.7em}{0.7em}}~\hyperref[fn:electrolyte]{Kohlrausch} & $a x - b x^{3/2}$ & 2 & F & Kohlrausch \cite{kohlrausch1900quadratwurzel}, theory \cite{onsager1927theorie} \\
\textcolor[HTML]{EB6834}{\rule[-0.05em]{0.7em}{0.7em}}~\hyperref[fn:electrolyte2]{Extended Kohlrausch} & $a x - b x^{3/2} - c x^{2}$ & 3 & F & extended, this project \\
\textcolor[HTML]{B04E27}{\rule[-0.05em]{0.7em}{0.7em}}~\hyperref[fn:quad_peak]{Quadratic} & $a + b x + c x^{2}$ & 3 & F & --- \\
\end{longtable}
}

\section{Best forms on the traffic automata}
\makeatletter
\makeatother
\begin{table}[htbp]
\centering
\small
\caption{Forms selected on the three traffic automata, fitted to the mean flow over the \LocAutoReps{} runs per size.
\textbf{AICc winner}, \textbf{\textit{R}\textsuperscript{2}}: the form with the lowest AICc in the unweighted least-squares fit and the \Rsq{} of this fit.
\textbf{lowest chi-squared}, \textbf{reduced chi-squared}: the form with the lowest chi-squared when each residual is divided by the standard error of the mean, and its reduced chi-squared.
A form that is the exact mean curve would give a reduced chi-squared near one.}
\label{tab:automata}
\begin{tabular}{>{\raggedright\arraybackslash}p{3.3cm} >{\raggedright\arraybackslash}p{4.0cm} r l r}
\toprule
\textbf{automaton} & \textbf{AICc winner} & \textbf{\textit{R}\textsuperscript{2}} & \textbf{lowest chi-squared} & \textbf{reduced chi-squared} \\
\midrule
Nagel--Schreckenberg & Constant + double power & 0.991 & Broken power law & $1.7\times10^{3}$ \\
Velocity-dependent randomization & Broken power law & 0.982 & Broken power law & $2.9\times10^{2}$ \\
Krauss & Constant + double power & 0.993 & Broken power law & $1.8\times10^{6}$ \\
\bottomrule
\end{tabular}
\end{table}

\end{document}